\documentclass[sigconf,nonacm,balance=false]{acmart}

\renewcommand\footnotetextcopyrightpermission[1]{}
\setcopyright{none}

\usepackage{booktabs}
\usepackage{multirow}
\usepackage{amsmath}
\usepackage{xcolor}
\usepackage{xspace}
\usepackage{subcaption}
\usepackage{tikz}
\usetikzlibrary{positioning,calc,arrows.meta,backgrounds,fit,shadows}
\usepackage{pifont}
\colorlet{oursC}{orange!85!black}     %
\colorlet{baseC}{blue!60!black}       %
\colorlet{passC}{black!45}            %
\colorlet{truthC}{white}              %
\colorlet{refC}{black!75}             %
\colorlet{inkL}{black!60}
\colorlet{badC}{red!70!black}          %
\tikzset{
  paperfig/.style={>={Stealth[length=1.5mm,width=1.2mm]}, line width=0.45pt, font=\fontsize{9}{10.8}\selectfont},
  frm/.style={draw=black!45, line width=0.4pt},
  grd/.style={draw=black!9, line width=0.3pt},
  tck/.style={inner sep=0pt, text=black!70, font=\fontsize{9}{10.6}\selectfont},
  lbl/.style={inner sep=1pt, text=inkL, font=\fontsize{9}{10.8}\selectfont, align=center},
  hdr/.style={inner sep=1pt, font=\fontsize{9.5}{11.4}\selectfont, align=center},
  truthline/.style={draw=truthC, line width=0.6pt, dash pattern=on 1.6pt off 0.9pt},
  oursline/.style={draw=oursC, line width=0.6pt},
  halo/.style={draw=white, line width=1.3pt},
  haloD/.style={draw=black!75, line width=1.3pt},
  tag/.style={fill=white, fill opacity=0.85, text opacity=1, inner sep=0.6pt, rounded corners=0.6pt, font=\fontsize{8}{9.4}\selectfont},
}

\newcommand{\sys}{ReDO\xspace}
\newcommand{\vb}{\mathbf{v}}
\newcommand{\ub}{\mathbf{u}}

\begin{document}

\title{\sys: Radar Ego-Velocity Estimation by Learning and Refining Doppler Evidence}

\author{Tingwei Chen \quad Yingqi Wang \quad Min Xu}
\renewcommand{\shortauthors}{Tingwei Chen, Yingqi Wang, and Min Xu}

\begin{abstract}
Ego-velocity is a key input to the odometry of hand-held devices, robots and micro-mobility vehicles. Single-chip mmWave radar measures it from the Doppler of the static world, which forms a cosine ridge in the Doppler--azimuth spectrum.
End-to-end networks have to learn this geometry from data, generalize poorly to other radar configurations and degrade under Doppler aliasing, and least-squares methods assign each cell a direction that the narrow array of a single-chip radar cannot resolve.
We present \sys, which keeps the geometry exact and learns only which cells to trust.
A parameter-free ridge voting layer turns a learned per-cell evidence map into a posterior over the full velocity grid, aliasing included, and is trained with frame-level labels.
One refinement step back-projects this posterior onto the spectrum to separate the heading, encoded at the zero-Doppler crossings, from velocity-independent leakage.
On Radarize, IQ-1M and ColoRadar, \sys lowers the median error of the best published learned baseline by 19--50\% with 340 to 410 times fewer parameters, and above the unambiguous velocity its error exceeds 0.5\,m/s on at most 0.5\% of the frames, against up to 79\% for published learned methods.
Transferred between datasets with frozen weights and the calibrated geometry of the target radar, it keeps the speed scale, has the lowest median error among the learned methods in seven of eight pairs, and between ColoRadar and the walking data of IQ-1M its gross-error rate stays at most 1.1\%.
On our own radar platform it estimates the speed zero-shot, comparable to the best baselines.
\end{abstract}

\keywords{FMCW radar, Doppler, ego-velocity estimation, Capon beamforming, Hough transform, physics-constrained learning, radar odometry, embedded sensing}

\maketitle

\section{Introduction}
\label{sec:intro}

Ego-velocity is the most direct quantity a moving radar can measure. Every static reflector returns a Doppler shift equal to the projection of the platform velocity onto its direction.
Single-chip FMCW radars are low-cost, work in darkness, smoke and featureless corridors, and are increasingly used for odometry on hand-held devices, robots and micro-mobility~\cite{lu2020milliego,sie2024radarize,huang2025grt}.
Estimating an accurate velocity for every radar frame remains difficult at both low and high speeds. At walking speed the Doppler signature of the scene spans a few resolution cells. At bicycle speed it exceeds the unambiguous Doppler velocity $v_{\max}$ and is aliased.

Existing methods fall into two classes.
\emph{Least-squares methods}~\cite{kellner2013instantaneous,doer2020ekf,stironja2024rave,babgei2026dsw} detect points or weight cells in the range--Doppler map, assign each a single direction and fit the velocity by robust least squares.
With eight horizontal virtual elements, the angle-FFT beam of a single-chip radar is about $14^\circ$ wide, so a cell often mixes several reflectors.
\emph{End-to-end} networks such as Radarize~\cite{sie2024radarize} and GRT~\cite{huang2025grt} regress the velocity from radar spectra.
They learn the Doppler geometry and the aliasing above $v_{\max}$ from data. Their $\ell_2$ loss returns the conditional mean, which for an ambiguous frame lies close to the most frequent training speeds. A network trained under one radar configuration also generalizes poorly to another. No existing method learns which cells to trust while keeping the full velocity likelihood fixed.

\begin{figure*}[t]
  \centering
  \input{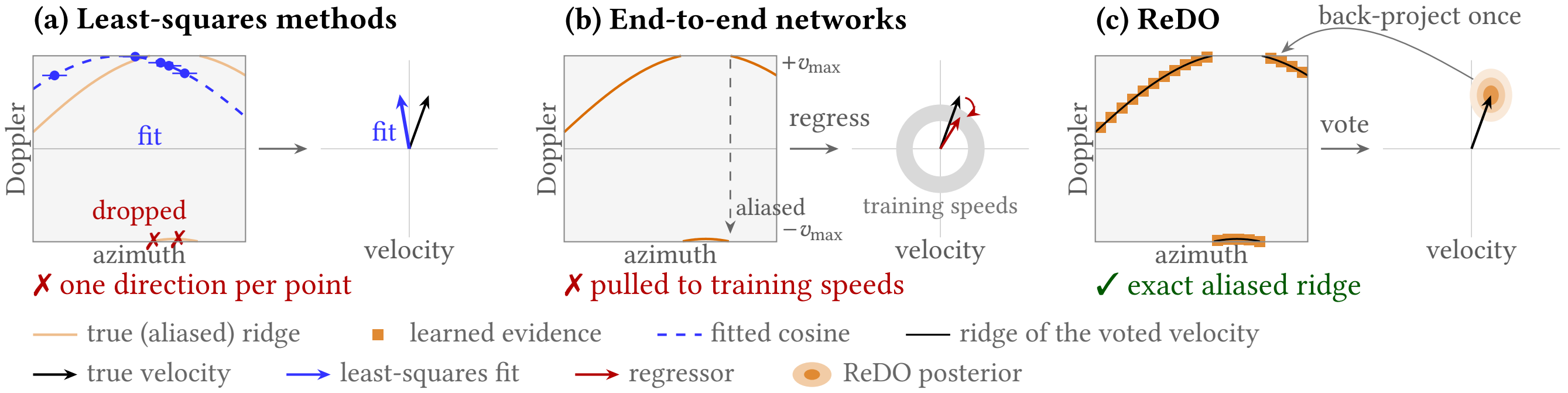}
  \caption{Three approaches to estimating the velocity from one frame in which the radar moves faster than $v_{\max}$ and the ridge is aliased. The error in (a) is exaggerated for illustration.}
  \label{fig:concept}
  \Description{Three panels: a Doppler-azimuth spectrum whose cosine ridge is aliased, read by a least-squares fit that misses the heading, by a regressor pulled towards frequent training speeds, and by ReDO, whose posterior peaks at the true velocity.}
\end{figure*}

Our key insight is that the geometry is known and only the evidence is not. A static world at velocity $\vb$ produces the ridge $v_r(\theta)=-(v_x\cos\theta+v_y\sin\theta)$, aliased modulo $2v_{\max}$.
Each velocity hypothesis can therefore collect the evidence along its own ridge, as in a Hough transform~\cite{duda1972hough}. We call this ridge voting. It has no parameters and gives the likelihood of every velocity hypothesis.
Ridge voting alone cannot distinguish static returns from side lobes of strong targets, zero-Doppler leakage, multipath or moving objects.
We present \sys, short for \emph{Refining DOppler evidence}, which learns a per-cell evidence map that separates static returns from clutter and obtains the velocity from it by ridge voting. The Doppler scale, the array geometry and the Doppler aliasing are parameters of the voting. The network never outputs a velocity, and the output is a posterior over the full velocity grid. Frame-level velocity labels suffice for training, because the gradient of the cross-entropy reaches every cell through back-projection. Since the geometry is not learned, the network is small. It takes two input channels, the spectrum and its 0.25\,s difference, and has 33k parameters, over 300 times fewer than the Radarize network or GRT.

Keeping the geometry exact exposes a second difficulty, the heading. Speed and heading are encoded in different cells. The speed comes from the point of largest Doppler magnitude on the cosine and the heading from the azimuths where the cosine crosses zero Doppler. At these azimuths the spectrum also contains a strong, velocity-independent line of leakage and coupling. A network that scores cells by their local appearance cannot distinguish a crossing from this line, and the resulting heading error grows with the speed. Back-projecting the velocity posterior indicates the cells that the current belief predicts to be static returns, including the crossings. \sys uses it for one \emph{physics-guided refinement} step, a learned update modeled on one cycle of mean-field inference~\cite{wainwright2008graphical}, in which back-projection is followed by a learned evidence update. The step halves the heading error on the bicycle test set and corrects standstill errors during sideways walking.

We evaluate \sys on Radarize~\cite{sie2024radarize}, IQ-1M~\cite{huang2025grt} and ColoRadar~\cite{kramer2022coloradar} with each dataset's own protocol. It lowers the median error of the best published learned baseline by 19--50\%, and above the unambiguous Doppler velocity its error exceeds 0.5\,m/s on at most 0.5\% of the frames, against up to 79\% for GRT. Against a regressor that we build with the same input, the gain is largest with several waveforms and Doppler aliasing. Transferred between datasets with frozen weights and the calibrated geometry of the target radar, it has the lowest median error among the learned methods in seven of eight pairs, and between ColoRadar and the walking data of IQ-1M its gross-error rate stays at most 1.1\%. On our own radar platform it estimates the speed zero-shot, comparable to the best baselines. Our contributions are summarized as follows.
\begin{itemize}
  \item A ridge-likelihood formulation of radar ego-velocity. Only the per-cell evidence is learned. The geometry, the Doppler scale and the Doppler aliasing stay in a fixed ridge-voting layer, and training needs velocity labels only. Because the geometry is a parameter of the voting, one model runs on radars with different configurations.
  \item An analysis of where speed and heading are encoded in the Doppler--azimuth spectrum. It explains why per-cell evidence fails on the zero-Doppler line and when global consistency matters, and leads to a physics-guided refinement step that supplies this consistency through back-projection.
  \item An evaluation on three datasets with their own protocols, against radar-only least-squares and learned baselines. It confirms the predictions of the analysis, and evaluations across datasets and on our own hardware show that the model transfers without retraining.
\end{itemize}

\section{Background and Motivation}
\label{sec:background}

\subsection{Doppler--Azimuth Spectrum of a Moving Radar}
\label{sec:bg:ridge}
A single-chip FMCW radar transmits $N_c$ chirps per transmitter in a frame. A range FFT over each chirp and a Doppler FFT over the chirps give a range--Doppler cube for every virtual antenna, and beamforming over the antennas adds the azimuth $\theta$.
Summing over range leaves the Doppler--azimuth spectrum $\ell(q,\theta)$, the power returned at Doppler bin $q$ from azimuth $\theta$.
For a planar radar moving with ego-velocity $\vb=(v_x,v_y)$, expressed in the radar frame, a static reflector at azimuth $\theta$ has the radial velocity
\begin{equation}
v_r(\theta) = -\,\vb\cdot\ub(\theta) = -(v_x\cos\theta + v_y\sin\theta) = -\|\vb\|\cos(\theta-\psi),
\label{eq:ridge}
\end{equation}
where $\ub(\theta)=(\cos\theta,\sin\theta)$ is the unit vector towards azimuth $\theta$ and $\psi$ is the heading. All static returns therefore lie on one cosine curve in the Doppler--azimuth plane, which appears in the spectrum as a curved line of high power (Fig.~\ref{fig:concept}). Following the image-processing term for a line of local maxima, we call it the \emph{ridge}.
A single cell constrains only the velocity component along its line of sight, so only the whole ridge determines $\vb$.
The speed and the heading are determined by different parts of the ridge, which \S\ref{sec:formulation} makes precise.

\textbf{Resolution and Doppler aliasing.}
With wavelength $\lambda$ and a same-transmitter revisit time $T$, the unambiguous radial velocity is $v_{\max}=\lambda/(4T)$ and the native Doppler bin is $\Delta v=2v_{\max}/N_c$. Across our datasets $\Delta v$ ranges from 0.038\,m/s indoors to 0.249\,m/s on the bicycle (Table~\ref{tab:datasets}). Because the ridge spans the whole field of view and each azimuth samples the cosine at a different offset within its Doppler bin, the velocity can be estimated well below $\Delta v$.
Radial velocities beyond $\pm v_{\max}$ are aliased, that is, folded back into this range, and the measured ridge becomes $\big(v_r(\theta)+v_{\max}\big)\bmod 2v_{\max}-v_{\max}$.
Two velocities produce the same aliased ridge only at isolated azimuths, so the aliased ridge still determines $\vb$ over a continuous field of view. In practice the discrete azimuths, noise and the search range of the velocity grid limit this.

Besides the static world, the spectrum contains the zero-Doppler line of leakage and coupling, side lobes of strong reflectors, multipath and moving objects, and an estimator has to decide which cells are static returns.

\subsection{Limitations of Existing Methods}
\label{sec:bg:fail}

Two classes of methods estimate $\vb$ from a single frame. \textbf{Least-squares methods} such as CFAR + RANSAC~\cite{kellner2013instantaneous,doer2020ekf}, RAVE~\cite{stironja2024rave} and DSW~\cite{babgei2026dsw} assign one direction to each detected point or cell and fit the velocity by robust least squares. \textbf{End-to-end networks} such as Radarize~\cite{sie2024radarize} and GRT~\cite{huang2025grt} regress $\vb$ from a Doppler--azimuth image or, in GRT, from the four-dimensional range--Doppler--azimuth--elevation spectrum. We identify five limitations.

\textbf{L1. One direction per cell.} In least-squares methods, eight horizontal virtual elements give an angle-FFT beam about $14^\circ$ wide. Finer angle sampling only interpolates within this beam, so a cell often mixes several reflectors. The direction error enters the regression matrix, where no weighting can correct it, and the velocity error it causes grows with the speed.

\textbf{L2. The geometry has to be learned.} An end-to-end network must infer \eqref{eq:ridge}, the Doppler scale and the array geometry from labels, although all three are known.

\textbf{L3. A point estimate regressed to the mean.} The $\ell_2$ loss of an end-to-end network returns the conditional mean, and for an ambiguous frame this mean lies near the most frequent training speeds. GRT over-estimates slow walking and under-estimates fast walking, and its bias falls linearly with the true speed and crosses zero where its training speeds concentrate (Fig.~\ref{fig:bias}), which is characteristic of shrinkage towards the training mean. When two velocities explain a frame, such as standstill and walking sideways, the regressor outputs a compromise, and the alternative hypotheses are lost to a downstream filter.

\textbf{L4. Gross errors under Doppler aliasing.} The evaluated least-squares methods take the measured Doppler as the radial velocity, so an aliased return enters the fit with the wrong sign, and the evaluated networks have to learn the aliasing from data. On the IQ-1M bicycle, the rate of gross errors of DSW and GRT therefore rises sharply above $v_{\max}$ (Fig.~\ref{fig:wrap}).

\textbf{L5. Poor generalization across radar configurations.} An end-to-end network trained under one radar configuration generalizes poorly to data from another. It learns the Doppler scale, the array geometry and the aliasing period of its training waveform only implicitly, and a different chirp count, chirp period or array maps the same velocity to other Doppler rows and azimuth bins.

\subsection{Design Insights}
\label{sec:bg:rq}
The least-squares methods commit each cell to one direction before the fit, and the end-to-end networks learn from data a measurement geometry that is known in closed form. Five design insights address these limitations. D4 follows from our own analysis in \S\ref{sec:formulation}.
\begin{itemize}
  \item \textbf{D1, learned evidence with fixed geometry} (L1, L2). Learning only which cells are reliable static returns, with the geometry and the Doppler scale fixed in ridge voting, is more accurate than assigning directions to cells or learning the geometry.
  \item \textbf{D2, posterior over the velocity grid} (L3). A posterior over the full velocity grid keeps competing hypotheses, such as standstill and sideways walking. Every hypothesis is scored with the same fixed geometry under a flat prior, which adds no preference for frequent training speeds.
  \item \textbf{D3, aliasing-aware ridge voting} (L4). Modeling the aliasing in ridge voting keeps the rate of gross errors low above $v_{\max}$.
  \item \textbf{D4, refinement by back-projection.} Back-projection, the transpose of ridge voting, supplies the global shape of the ridge that a local evidence network cannot see and corrects the heading at the zero-Doppler crossings.
  \item \textbf{D5, geometry as a parameter} (L5). Because the geometry is a parameter of ridge voting, an evidence network trained under one radar configuration runs under another with the geometry of that configuration and without retraining.
\end{itemize}

\section{Problem Formulation}
\label{sec:formulation}

Appendix~\ref{app:notation} lists the notation.

\textbf{Setting.} Given the Doppler--azimuth spectrum $\ell$ of frame $k$, estimate the planar ego-velocity $\vb_k$ of the radar. We assume that static reflectors provide most of the returns, that the sensor moves in the plane of its horizontal array, and that moving objects, multipath and leakage are clutter. Labels are frame-level velocities from a reference system. No cell is labeled.

\textbf{Measurement model.} Let $z(q,\theta)\in\{\text{static},\text{clutter}\}$ indicate whether cell $(q,\theta)$ is a static return. Given $\vb$, a static cell can only lie on the aliased ridge $R(\vb)=\{(q_{\vb}(\theta),\theta)\}$ with
\begin{equation}
q_{\vb}(\theta) = \frac{N_D}{2} - \frac{s\,\vb\cdot\ub(\theta)}{\delta_D} \pmod{N_D},
\label{eq:qv}
\end{equation}
where $q$ indexes the $N_D$ Doppler rows of the spectrum, with zero Doppler in row $N_D/2$, $\delta_D=2v_{\max}/N_D$ is the row spacing, and $s$ is a calibrated Doppler scale. The modulus is the Doppler aliasing of \S\ref{sec:bg:ridge}. The spectrum is the static ridge plus clutter plus noise, and the clutter has structure. The zero-Doppler line of leakage and coupling is the ridge $R(\mathbf 0)$ and appears in every frame. A strong reflector spreads along azimuth at its own Doppler, and multipath produces mirrored ridges.

\textbf{Independent-clutter approximation.} If clutter cells are conditionally independent given $\vb$, the likelihood factorizes over cells and
\begin{equation}
\begin{aligned}
\log p(\ell\mid\vb) &= \sum_\theta L\big(q_{\vb}(\theta),\theta\big) + \text{const},\\
L(q,\theta) &= \log\frac{p(\ell(q,\theta)\mid\text{static})}{p(\ell(q,\theta)\mid\text{clutter})}.
\end{aligned}
\label{eq:loglik}
\end{equation}
The velocity enters only through the index $q_{\vb}(\theta)$. The likelihood is therefore ridge voting, a fixed linear operator $A$ applied to the per-cell log-likelihood ratio, $\log p(\ell\mid\vb)=(A\,\mathrm{vec}(L))_{\vb}+\text{const}$, where $\mathrm{vec}$ stacks a map into a vector. $A$ has one or two non-zero entries per velocity and azimuth, and with a flat prior on a velocity grid the posterior is $P(\vb)=\mathrm{softmax}(A\,\mathrm{vec}(L))$.
The geometry $A$ is known for each radar up to a few calibration constants. The ratio $L$ depends on the radar and on the scene and has no closed form, so an evidence network \emph{learns} an estimate $\hat L$ from the spectrum while $A$ stays fixed. The network may take earlier frames as input. The likelihood is that of the current spectrum. Because only frame-level labels exist, $\hat L$ is trained through $A$. With $p(\vb)$ a label distribution on the velocity grid, the cross-entropy $\mathcal L$ between $p$ and $P$ has the gradient $\partial\mathcal L/\partial\,\mathrm{vec}(\hat L)=A^\top(P-p)$, which raises the cells on the true ridge and lowers the cells that support competing ridges. This is the first pass of \sys.

\textbf{Where the approximation fails.} Leakage, side lobes, multipath and moving objects form lines and patches, so independence is an approximation. The network computes $\hat L$ from a local patch and still suppresses such structures wherever they differ in appearance from a ridge segment. The approximation breaks down where a ridge crosses the zero-Doppler line, because a local patch there cannot distinguish the two.

\textbf{Structured clutter and mean-field inference.} With structured clutter, a cell can be explained by the static ridge or by a clutter structure, and which explanation holds depends on the other cells and on $\vb$. The likelihood no longer factorizes and the exact posterior is intractable. A common approximation is mean-field variational inference~\cite{wainwright2008graphical}, $p(\vb,z\mid\ell)\approx Q(\vb)\,Q(z)$, which alternates two updates. The velocity update keeps the form of \eqref{eq:loglik} with an \emph{effective} evidence $L_{\text{eff}}$, the expected log-likelihood ratio under $Q(z)$, so that $Q(\vb)\propto\exp\big(A\,\mathrm{vec}(L_{\text{eff}})\big)$. The cell update needs, for every cell, the probability that the static ridge passes through it,
\begin{equation}
S(q,\theta)=\sum_{\vb}Q(\vb)\,\mathbf 1\big[q=q_{\vb}(\theta)\big]=\big(A^\top Q(\vb)\big)(q,\theta),
\label{eq:resp}
\end{equation}
where $\mathbf 1[\cdot]$ is the indicator function, which is one if the condition holds and zero otherwise. $S$ is the back-projection of the velocity posterior, which we call the consistency map. The cell update then re-estimates the effective evidence from the observation and $S$, $L_{\text{eff}}\leftarrow f(\ell,S)$. The function $f$ encodes how the static ridge competes with the clutter structures. It has no closed form for real clutter, so it is learned. The first pass is the first velocity update with an uninformative $Q(\vb)$, for which $A^\top Q$ carries no information about the velocity. One more cycle is the physics-guided refinement of \S\ref{sec:design:refine}. If clutter were independent, $f$ would not depend on $S$ and the refinement could not help.

\textbf{Speed and heading information.} Write $\vb=V(\cos\psi,\sin\psi)$ and split a velocity error into an along-track part $\delta v_\parallel$, the speed error, and a cross-track part $\delta v_\perp\approx V\,\delta\psi$, the heading error. By \eqref{eq:ridge},
\begin{equation}
\delta v_r(\theta) = -\,\delta v_\parallel\cos(\theta-\psi)\;-\;\delta v_\perp\sin(\theta-\psi),
\label{eq:split}
\end{equation}
so with $w(\theta)$ the weight with which the ridge cell at azimuth $\theta$ is recognized, the diagonal entries of the Fisher information of the two components are
\begin{equation}
I_\parallel\propto\sum_\theta w(\theta)\cos^2(\theta-\psi),\qquad I_\perp\propto\sum_\theta w(\theta)\sin^2(\theta-\psi).
\label{eq:fisher}
\end{equation}
The speed is most sensitive to the cells around the point of largest Doppler magnitude on the cosine, $\theta\approx\psi$, far from zero Doppler. The heading is most sensitive to the cells around $\theta\approx\psi\pm90^\circ$, where $v_r=0$, so the cells that carry it lie where every ridge crosses the zero-Doppler line $R(\mathbf 0)$, the strongest clutter structure. Both explanations account for the same cells there. A first pass that scores cells by local appearance treats the whole line uniformly. It either loses $w(\theta)$ where $\sin^2(\theta-\psi)$ is largest or biases the heading. The coupling therefore affects the cross-track error $V\delta\psi$, which grows with the speed. When walking sideways, the crossing lies in the middle of the field of view and the line biases the whole posterior towards standstill.

\textbf{A single refinement step.} $S$ needs to mark the crossing only to within the width of the zero-Doppler band. Near a crossing at azimuth $\theta_c$, $|v_r|\approx V|\theta-\theta_c|$, so the ridge stays within one Doppler bin of zero over $\Delta\theta\approx\Delta v/V$. When the first-pass heading error is smaller than this width, one cycle identifies the correct cells and brings the iteration close to its fixed point, as for one-step estimators started from a good initial value~\cite{lecam1956onestep}.

\textbf{Testable predictions.} D1 to D3 and D5 are properties of ridge voting and of the first pass, which \S\ref{sec:eval:rq1}--\S\ref{sec:eval:rq3} and \S\ref{sec:eval:cross} test. For the refinement step of D4, the analysis above predicts five effects, which \S\ref{sec:eval:refine} tests one by one.
\begin{itemize}
  \item \textbf{P1, heading.} The gain lies in the cross-track error, because the cells that carry the heading sit at the zero-Doppler crossings \eqref{eq:fisher}.
  \item \textbf{P2, speed.} The gain grows with the speed, because the cross-track error is $V\delta\psi$.
  \item \textbf{P3, sideways walking.} The step corrects frames in which the first pass selects standstill, because there the crossing lies in the middle of the field of view.
  \item \textbf{P4, one step.} One step suffices when the first-pass heading error is below the width $\Delta v/V$ of the zero-Doppler band.
  \item \textbf{P5, back-projection.} The gain comes from the back-projection $S$, so an extra network pass without $S$ does not reproduce the gain.
\end{itemize}

\section{\sys Design}
\label{sec:design}

\begin{figure*}[t]
  \centering
  \input{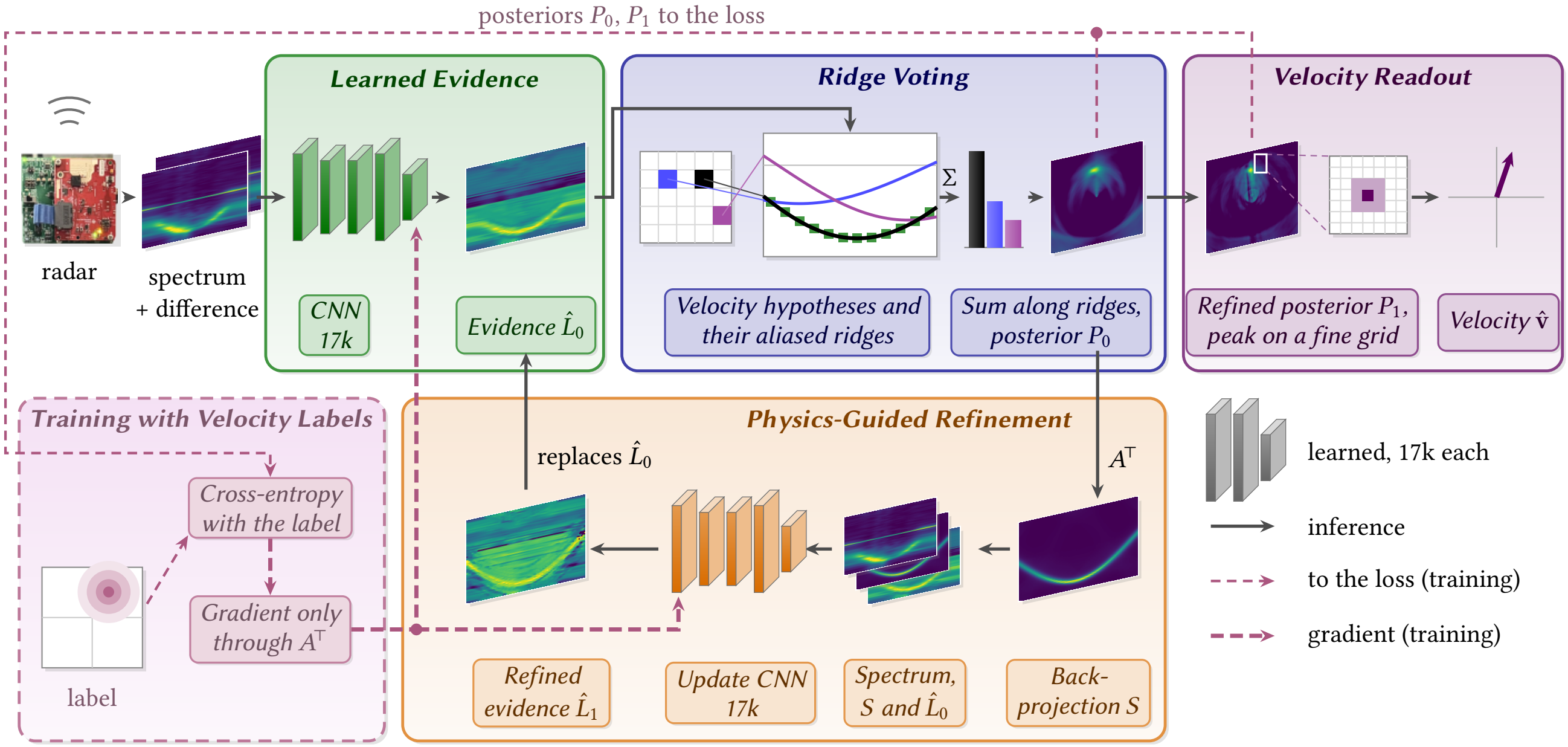}
  \caption{\sys pipeline on one bicycle validation frame. In ridge voting, each velocity hypothesis and its ridge share a color, and the black ridge collects the most evidence. In training, the gradient reaches both networks only through the fixed ridge voting and back-projection.}
  \label{fig:overview}
  \Description{Block diagram of ReDO: Capon spectrum, learned evidence network, ridge voting, back-projection to a consistency map, one evidence update, and the velocity readout.}
\end{figure*}

Fig.~\ref{fig:overview} shows the pipeline of \sys. The first-pass network maps the Doppler--azimuth spectrum (\S\ref{sec:design:spectrum}) to an evidence map (\S\ref{sec:design:learn}). Ridge voting turns the map into a velocity posterior, and back-projection turns the posterior into a consistency map (\S\ref{sec:design:ridge}). One refinement step updates the evidence with this map, and a second vote gives the final posterior and the estimate (\S\ref{sec:design:refine}).

\subsection{Doppler--Azimuth Spectrum}
\label{sec:design:spectrum}
For each frame we compute range and Doppler FFTs and compensate the time-division-multiplexing phase of all three transmitter slots.
The single-chip array has eight horizontal virtual elements and four elements of the elevated transmitter, which sit half a wavelength higher at horizontal positions 2--5.
For every Doppler row $q$ we estimate the $12\times12$ spatial covariance over all range bins, which serve as snapshots, and evaluate the Capon spectrum~\cite{capon1969}
\begin{equation}
C(q,\theta)=\big(\mathbf a(\theta)^{H}\mathbf R_q^{-1}\mathbf a(\theta)\big)^{-1},\qquad a_i(\theta)=e^{\,j\pi h_i\sin\theta},
\label{eq:capon}
\end{equation}
at 180 azimuth angles and elevation zero, where $h_i$ is the horizontal position of element $i$ and $\mathbf R_q$ is diagonally loaded.
The elevated elements add no horizontal aperture but give the adaptive beamformer four more degrees of freedom to null interferers.
The input is the log spectrum $\ell(q,\theta)=\log C$ minus its frame median, without detection or thresholding.

\subsection{Ridge Voting and Back-Projection}
\label{sec:design:ridge}
Given an evidence map $\hat L(q,\theta)$, the score of a velocity hypothesis is the sum of the evidence along its aliased ridge \eqref{eq:qv},
\begin{equation}
E(\vb) = \sum_\theta \hat L\big(q_{\vb}(\theta),\theta\big),
\label{eq:energy}
\end{equation}
with linear interpolation along Doppler.
Ridge voting is linear, $E=A\,\mathrm{vec}(\hat L)$ with a fixed sparse operator $A$. It has no parameters and is differentiable.
Under the model of \S\ref{sec:formulation} it is the log-likelihood, and $\mathrm{softmax}(\tau E)$ is the velocity posterior under a flat prior.
$E$ is evaluated on a coarse velocity grid that covers the speeds of the platform. The grid enters only $A$, so the same evidence network runs on any grid.
Back-projection, the transpose $A^\top$, maps a distribution over velocities back onto the spectrum through the same geometry \eqref{eq:resp}.

\subsection{Learned Evidence}
\label{sec:design:learn}

\textbf{First-pass network.} A small fully convolutional network maps the input channels $x$ to $\hat L_0(q,\theta)$, its estimate of the log-likelihood ratio $L$ of \S\ref{sec:formulation}. It has a $1\times1$ input layer, four residual blocks with 16 channels and $3\times5$ kernels in Doppler and azimuth, dilated along Doppler by 1, 2, 4 and 8, and a $1\times1$ head, 17k parameters in total. The dilations count native Doppler bins, so the same weights serve radars whose spectra are zero-padded to more Doppler rows. Padding is circular in Doppler, so the aliased ridge stays continuous. The receptive field of each output spans 31 native Doppler bins and 17 azimuth bins.

\textbf{Inputs.} The network takes two channels, the log spectrum $\ell_k$ and its difference $\ell_k-\ell_{k'}$ to the frame $k'$ that lies 0.25\,s earlier. The difference cancels structures that do not depend on the ego-velocity, such as zero-Doppler leakage and coupling, while the static-world ridge moves with every small velocity change and its fine structure changes as the sensor moves.

\textbf{Training.} Only frame-level velocity labels are available.
We place a Gaussian $p(\vb)$, one grid step wide, at the label and minimize the cross-entropy between $p$ and $\mathrm{softmax}(\tau E)$ with a learned temperature $\tau$, both on the coarse grid and on a finer local grid around the label.
Its gradient reaches every cell through $A^\top$ (\S\ref{sec:formulation}). Because the output is a distribution over the full grid, an ambiguous frame keeps all its peaks.

\subsection{Physics-Guided Refinement}
\label{sec:design:refine}
The refinement is modeled on one cycle of the mean-field updates for structured clutter (\S\ref{sec:formulation}), with a learned cell update. It combines ridge voting, back-projection and a learned cell update:
\begin{align}
P_0 &= \mathrm{softmax}\big(\tau\,A\,\mathrm{vec}(\hat L_0)\big),\qquad S = A^\top P_0,\nonumber\\
\hat L_1 &= \hat L_0 + g_\phi\big(x,\,S,\,\hat L_0\big),\qquad P_1 = \mathrm{softmax}\big(\tau\,A\,\mathrm{vec}(\hat L_1)\big),
\label{eq:refine}
\end{align}
where $x$ are the original input channels. The update $g_\phi$ has the architecture of the first-pass network and its own 17k parameters, and takes $S$ and $\hat L_0$, each scaled to a maximum of one, as two additional input channels.
The consistency map $S$ of \eqref{eq:resp} is the posterior-weighted superposition of the static-world ridges of all hypotheses. On the zero-Doppler line it is large only where the ridge of the current posterior crosses it.
The update $g_\phi$ takes the role of the cell update $f$ and is the only learned part of the step.
The feedback is the whole posterior, so a broad posterior keeps competing hypotheses such as standstill and motion in the map. Both $\hat L_0$ and $\hat L_1$ are supervised with the cross-entropy above, weighted 0.5 and 1, and the gradient flows through $A^\top$.
The step could be repeated with shared weights, as in algorithm unrolling~\cite{monga2021unrolling}, and \S\ref{sec:formulation} predicts that one step suffices.

\textbf{Velocity readout.}\label{sec:design:readout} The estimate $\hat\vb_k$ of frame $k$ is the peak of $P_1$. A local search on finer grids around the coarse peak locates it below the coarse grid step. \sys reports the posterior and its peak for every frame without temporal filtering, so a tracker or a fusion filter can use the posterior directly.

\subsection{Physical Calibration}
\label{sec:design:cal}
Ridge voting uses a calibrated geometry with the Doppler scale $s$, the mount yaw, an azimuth map $\sin\theta'=\alpha\sin\theta+\beta$, the lever arm between the radar and the point whose velocity the reference reports, a time offset and a constant velocity bias. They are fitted on training sequences by maximizing the ridge score $E$ at the reference velocity.
Calibration absorbs offsets on the radar side, such as array spacing and mounting, and on the reference side, such as the axis definitions of its coordinate system and its time stamps. Each radar keeps its own geometry while the networks are shared, which \S\ref{sec:eval:cross} tests across datasets. Calibration needs a reference and is optional. Without one, the waveform parameters alone give the geometry, and \S\ref{sec:eval:deploy} runs \sys this way.

\section{Evaluation}
\label{sec:eval}
After the setup in \S\ref{sec:eval:setup} and the overall accuracy in \S\ref{sec:eval:main}, \S\ref{sec:eval:rq1}--\S\ref{sec:eval:cross} test the design insights D1--D5 in order, and \S\ref{sec:eval:deploy} validates \sys zero-shot on our own radar platform. \S\ref{sec:eval:cost} reports model size and runtime.

\subsection{Setup}
\label{sec:eval:setup}
\begin{table}[t]
  \centering\large
  \setlength{\tabcolsep}{2.6pt}
  \caption{Datasets and radar configurations. $\Delta v$ is the native Doppler resolution and $N_D$ the number of Doppler rows after zero-padding.}
  \label{tab:datasets}
  \begin{tabular}{lcccc}
    \toprule
    Dataset & Rate [Hz] & $\Delta v$ [m/s] & $v_{\max}$ [m/s] & $N_D$\\
    \midrule
    IQ-1M~\cite{huang2025grt} indoor & 20 & 0.038 & 1.22 & 64\\
    IQ-1M outdoor & 20 & 0.056 & 1.79 & 64\\
    IQ-1M bicycle & 20 & 0.249 & 7.98 & 64\\
    Radarize~\cite{sie2024radarize} & 30 & 0.115 & 1.83 & 128\\
    ColoRadar~\cite{kramer2022coloradar} & 10 & 0.038 & 2.45 & 128\\
    Self-collected & 20 & 0.038 & 1.22 & 64\\
    \bottomrule
  \end{tabular}
\end{table}

\textbf{Datasets and protocols.} Each dataset is split into training, validation and test data according to its original protocol.
\emph{Radarize}~\cite{sie2024radarize} contains hand-held, cart and robot sequences with a T265 reference. We use its five official folds with their training, validation and test sequences, one model per fold, applied to every 30\,Hz frame.
\emph{IQ-1M}~\cite{huang2025grt} has three waveform configurations, indoor, outdoor walking and bicycle, with a lidar-SLAM reference. We follow GRT's official split and data loader. The first 80\% of each of the 135 training traces is used for training and the last 20\% for validation, and the 25 official test traces are scored with their exclusion ranges. As in GRT, one model covers the three configurations. Training and validation use every fifth frame, and the test uses all frames at 20\,Hz.
\emph{ColoRadar}~\cite{kramer2022coloradar} was recorded with a single-chip AWR1843 and a lidar-IMU SLAM reference. It has no ego-velocity protocol, so we split its 44 walking sequences by sequence. Run0 of every group and two more runs form the test set, and run2 of every group forms the validation set.
The \emph{self-collected} dataset has 12 indoor recordings from our IWR1843 push-cart platform with a Kinect~v2 RGB-D camera and is used only for zero-shot testing.
Frames near a sequence end or outside the coarse velocity grid are excluded from training only.

\textbf{Implementation.} \sys is trained once per dataset, and once per fold on Radarize, with one set of hyper-parameters. It uses AdamW with a learning rate of $2\cdot10^{-3}$, a one-cycle schedule and weight decay $10^{-4}$, and batches of 16 frames, or 8 on the larger bicycle grid. Every run takes about 21k steps, which is one epoch on the 280k IQ-1M frames, two per Radarize fold and eight on ColoRadar, and the regressor uses the same schedule. The checkpoint with the lowest validation median is tested. The coarse velocity grid spans $\pm2$\,m/s in steps of 0.04\,m/s for walking on IQ-1M and Radarize, $\pm2.4$\,m/s on ColoRadar and $\pm11$\,m/s in steps of 0.16\,m/s for the bicycle. The readout then searches two $21\times21$ grids around the peak, first with one tenth of the coarse step and then with steps of 1\,mm/s, or 2\,mm/s for the bicycle.

\textbf{Baselines.} All baselines use radar only, as \sys does. They are CFAR + RANSAC~\cite{kellner2013instantaneous,doer2020ekf}, RAVE~\cite{stironja2024rave} with its released default parameters on the same CFAR point clouds, DSW~\cite{babgei2026dsw} in our re-implementation of its radar front end, without the inertial fusion of the original system, the Radarize network~\cite{sie2024radarize}, GRT~\cite{huang2025grt}, and a convolutional regressor that we build as a control. The regressor receives the same input as \sys, including the Doppler and azimuth coordinates of every cell, and replaces ridge voting by a regression head trained with an $\ell_2$ loss. CFAR + RANSAC and RAVE hold the last estimate when RANSAC fails. GRT and the least-squares methods take one frame as input. The Radarize network takes a buffer of three frames on its own data, as released. \sys and the regressor take the current frame and the frame 0.25\,s earlier. Every method outputs one estimate per frame, without temporal filtering. GRT and the Radarize network learn the mapping to the reference of each dataset from its training labels, and \sys and DSW use the calibrated geometry of \S\ref{sec:design:cal}.
For the Radarize network we use the released per-fold weights on Radarize and retrain it with the authors' code on IQ-1M and ColoRadar. For GRT we run the released small velocity checkpoint with the authors' inference code on every IQ-1M test frame, and on Radarize and ColoRadar we fine-tune the released pre-trained encoder with their code. On Radarize the labels are given in Doppler bins, because with labels in m/s the loss is nearly flat below 1\,m/s and GRT does not converge.

\textbf{Metrics.}
The error of a frame is the norm of the planar ego-velocity error, $\|\hat\vb-\vb\|$, and every frame is scored. The errors are heavy-tailed. Most frames are accurate to a few centimeters per second, and a few fail by more than the speed itself. We therefore report three statistics, the same for every method. The median describes a typical frame. The mean, the mean absolute error used by most prior work~\cite{do2024creve,wang2025sddiff}, weights each failure by its size. The percentage of frames with an error above 0.5\,m/s counts the failures. Fig.~\ref{fig:cdf} shows the full distribution. Velocities are scored at 20\,Hz on IQ-1M and at 10\,Hz on ColoRadar. On Radarize the per-frame estimates are averaged over pairs of frames to match the 15\,Hz output of the released network.

\subsection{Overall Accuracy}
\label{sec:eval:main}
\begin{table*}[t]
  \centering
  \caption{Test error, median / mean in m/s / percentage of frames above 0.5\,m/s, the best of each in bold. $\dagger$ marks released weights and $\ddagger$ models retrained or fine-tuned with the authors' code. The regressor has the same input as \sys.}
  \label{tab:main}
  \setlength{\tabcolsep}{1.5pt}
  \begin{tabular}{lcccccr}
    \toprule
    Method & Radarize & IQ indoor & IQ outdoor & IQ bicycle & ColoRadar & Params\\
    \midrule
    CFAR + RANSAC~\cite{kellner2013instantaneous} & 0.057\,/\,0.620\,/\,8.1\% & 0.065\,/\,0.106\,/\,2.0\% & 0.102\,/\,0.473\,/\,14.8\% & 0.541\,/\,4.258\,/\,52.8\% & 0.098\,/\,0.202\,/\,11.1\% & n/a\\
    RAVE~\cite{stironja2024rave} & 0.057\,/\,1.203\,/\,10.5\% & 0.066\,/\,0.122\,/\,1.6\% & 0.101\,/\,0.477\,/\,7.6\% & 0.449\,/\,4.212\,/\,45.8\% & 0.123\,/\,0.273\,/\,17.8\% & n/a\\
    DSW~\cite{babgei2026dsw} & 0.052\,/\,0.071\,/\,0.5\% & 0.061\,/\,0.077\,/\,0.5\% & 0.087\,/\,0.154\,/\,5.6\% & 0.640\,/\,1.438\,/\,62.1\% & 0.083\,/\,0.109\,/\,1.2\% & n/a\\
    Radarize net~\cite{sie2024radarize} & 0.051\,/\,0.068\,/\,0.3\%$^\dagger$ & 0.060\,/\,0.087\,/\,0.8\%$^\ddagger$ & 0.074\,/\,0.091\,/\,0.7\%$^\ddagger$ & 0.131\,/\,0.272\,/\,4.3\%$^\ddagger$ & 0.076\,/\,0.095\,/\,0.3\%$^\ddagger$ & 11.2M\\
    GRT~\cite{huang2025grt} & 0.043\,/\,0.059\,/\,\textbf{0.1\%}$^\ddagger$ & 0.063\,/\,0.080\,/\,0.5\%$^\dagger$ & 0.075\,/\,0.083\,/\,\textbf{0.2\%}$^\dagger$ & 0.146\,/\,0.280\,/\,5.9\%$^\dagger$ & 0.082\,/\,0.097\,/\,0.2\%$^\ddagger$ & 13.5M\\
    Regressor & 0.033\,/\,\textbf{0.046}\,/\,\textbf{0.1\%} & 0.046\,/\,0.062\,/\,\textbf{0.4\%} & 0.049\,/\,0.058\,/\,\textbf{0.2\%} & 0.099\,/\,0.223\,/\,3.2\% & 0.063\,/\,\textbf{0.082}\,/\,0.2\% & 0.3M\\
    \midrule
    \sys & \textbf{0.032}\,/\,0.047\,/\,0.2\% & \textbf{0.034}\,/\,\textbf{0.049}\,/\,0.5\% & \textbf{0.037}\,/\,\textbf{0.044}\,/\,\textbf{0.2\%} & \textbf{0.073}\,/\,\textbf{0.196}\,/\,\textbf{2.8\%} & \textbf{0.062}\,/\,\textbf{0.082}\,/\,\textbf{0.1\%} & 33k\\
    \bottomrule
  \end{tabular}
\end{table*}
\begin{figure*}[t]
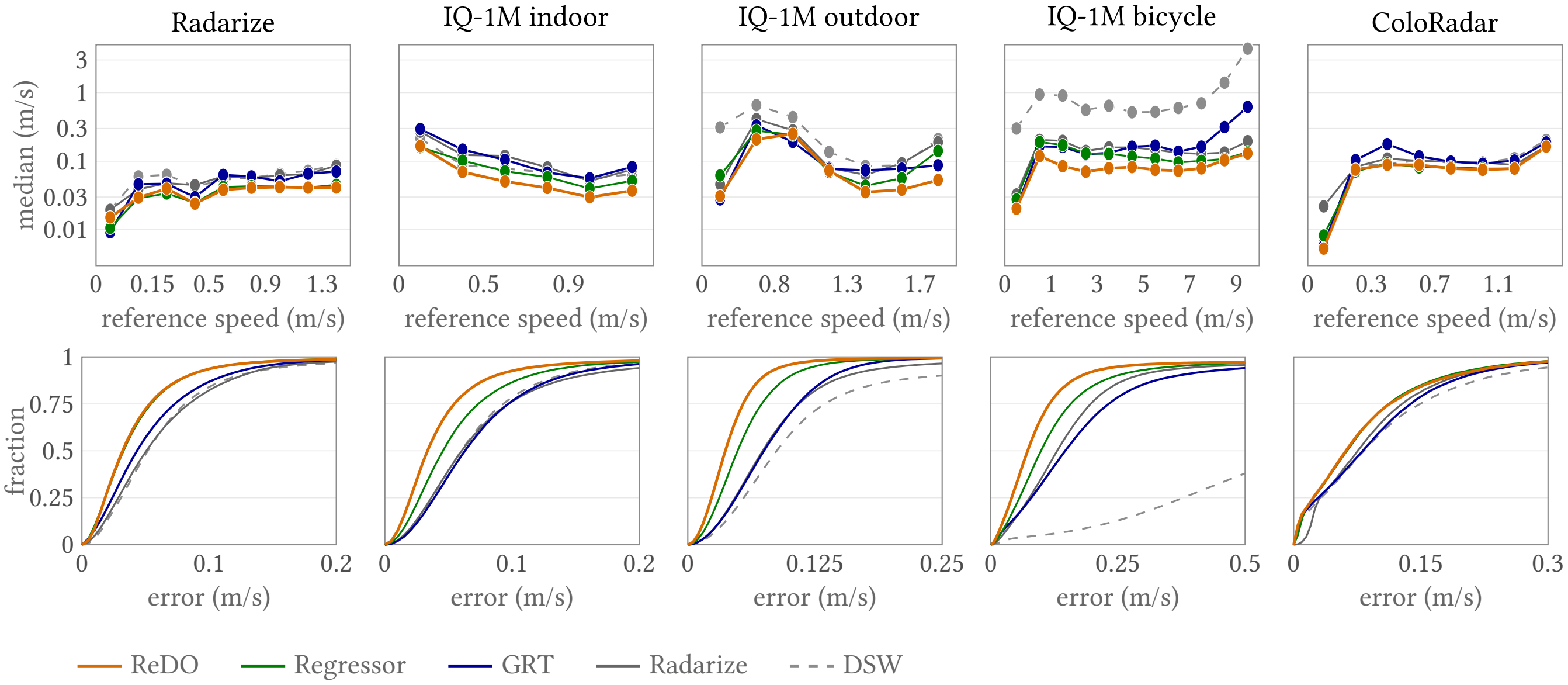

  \centering
  \input{figures/gen/fig_speed}\\[1mm]
  \input{figures/gen/fig_cdf}
  \caption{Median test error per reference-speed bin (top) and cumulative distribution of the per-frame test error (bottom).}
  \label{fig:speed}\label{fig:cdf}
  \Description{Top: five log-scale plots of median error against reference speed; ReDO has the lowest error in most bins. Bottom: five cumulative error distributions; the ReDO curve rises fastest on every dataset.}
\end{figure*}
\sys has the lowest median on every dataset and the fewest gross errors on the bicycle and on ColoRadar (Table~\ref{tab:main}, Fig.~\ref{fig:cdf}). The best published learned baseline is GRT fine-tuned on Radarize and the Radarize network on the other datasets. \sys lowers its median error by 26\% on Radarize, 44\% indoors, 50\% outdoors, 44\% on the bicycle and 19\% on ColoRadar. With the mean error, \sys is best on the three IQ-1M configurations and comparable to the regressor on Radarize and ColoRadar. \sys has the lowest median error in most speed bins (Fig.~\ref{fig:speed}). On the bicycle its margin over GRT and DSW is largest above $v_{\max}$, and the regressor comes close at the highest speeds. \sys and the regressor also read the frame 0.25\,s earlier, while GRT and the least-squares methods read one frame, so the regressor is the control for the input.

\subsection{Learned Evidence}
\label{sec:eval:rq1}

\textbf{Ridge voting and a regression head.} We compare \sys with a convolutional regressor that has nine times the parameters and is trained with an $\ell_2$ loss on the same two input channels and data. The median error of \sys is 17--27\% lower on IQ-1M validation (Table~\ref{tab:ablation}) and 24--26\% lower on the IQ-1M test set with the final models (Table~\ref{tab:main}). On Radarize and ColoRadar, each with a single waveform, the two medians are within 0.001\,m/s. The 17k-parameter \sys w/o refinement is also more accurate on every configuration, and ridge voting on training-free evidence, the log spectrum minus its mean over azimuth, is 2.7 times worse on the bicycle. The regressor has to learn the Doppler geometry, its scale and the Doppler aliasing from labels, and \sys learns only which cells are reliable. The gap is largest where that geometry varies, with one model for three waveforms and speeds up to 11\,m/s, and it grows across radar configurations (\S\ref{sec:eval:cross}).

\textbf{Frame difference.} Without learning, ridge voting on $|\ell_k-\ell_{k'}|$ has a median error of 0.15\,m/s on IQ-1M indoors, against 0.90\,m/s on $\ell$. Without the difference channel the validation error of \sys rises by 55\% indoors and 24\% outdoors. The regressor receives the same two frames, so the gap comes from ridge voting.

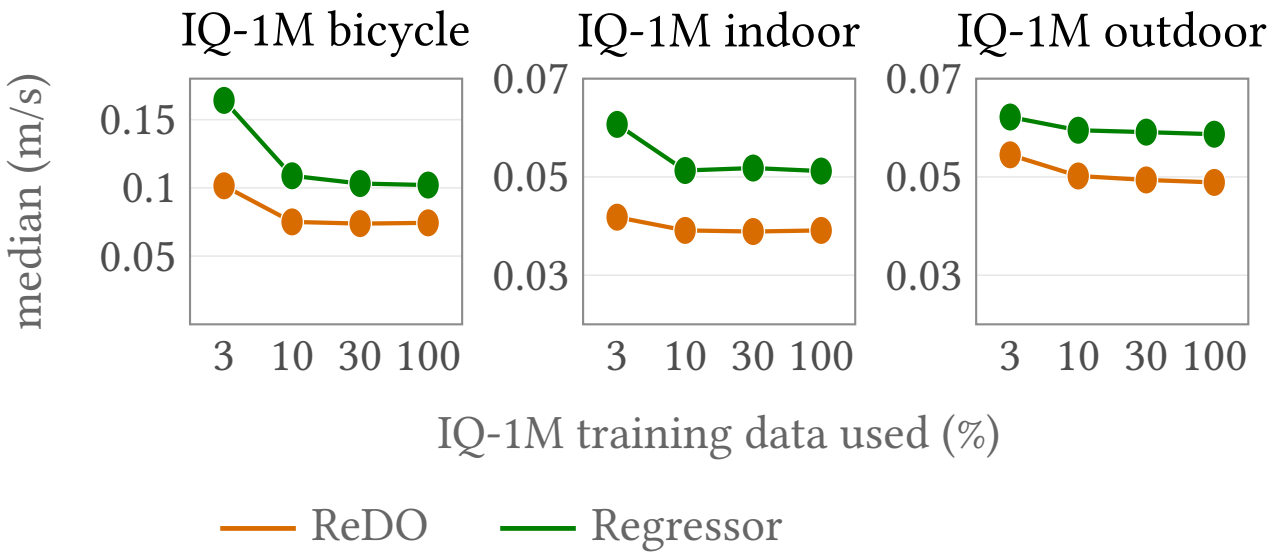
\begin{figure}[t]
  \centering
  \begin{tikzpicture}[paperfig, x=1mm, y=1.25mm]
\draw[grd] (10.00,9.61) -- ++(18.00,0); \node[tck, anchor=east] at (9.20,9.61) {0.05};
\draw[grd] (10.00,13.22) -- ++(18.00,0); \node[tck, anchor=east] at (9.20,13.22) {0.1};
\draw[grd] (10.00,16.83) -- ++(18.00,0); \node[tck, anchor=east] at (9.20,16.83) {0.15};
\node[tck, anchor=north] at (12.25,5.20) {3};
\node[tck, anchor=north] at (16.75,5.20) {10};
\node[tck, anchor=north] at (21.25,5.20) {30};
\node[tck, anchor=north] at (25.75,5.20) {100};
\draw[frm] (10.00,6.00) rectangle ++(18.00,13.00);
\draw[green!50!black, solid, line width=0.8pt] (12.25,17.85) -- (16.75,13.86) -- (21.25,13.45) -- (25.75,13.37);
\fill[green!50!black, draw=white, line width=0.25pt] (12.25,17.85) circle (0.75);
\fill[green!50!black, draw=white, line width=0.25pt] (16.75,13.86) circle (0.75);
\fill[green!50!black, draw=white, line width=0.25pt] (21.25,13.45) circle (0.75);
\fill[green!50!black, draw=white, line width=0.25pt] (25.75,13.37) circle (0.75);
\draw[oursC, solid, line width=0.8pt] (12.25,13.33) -- (16.75,11.42) -- (21.25,11.33) -- (25.75,11.37);
\fill[oursC, draw=white, line width=0.25pt] (12.25,13.33) circle (0.75);
\fill[oursC, draw=white, line width=0.25pt] (16.75,11.42) circle (0.75);
\fill[oursC, draw=white, line width=0.25pt] (21.25,11.33) circle (0.75);
\fill[oursC, draw=white, line width=0.25pt] (25.75,11.37) circle (0.75);
\node[hdr, anchor=south] at (19.00,19.80) {IQ-1M bicycle};
\draw[grd] (36.00,8.60) -- ++(18.00,0); \node[tck, anchor=east] at (35.20,8.60) {0.03};
\draw[grd] (36.00,13.80) -- ++(18.00,0); \node[tck, anchor=east] at (35.20,13.80) {0.05};
\draw[grd] (36.00,19.00) -- ++(18.00,0); \node[tck, anchor=east] at (35.20,19.00) {0.07};
\node[tck, anchor=north] at (38.25,5.20) {3};
\node[tck, anchor=north] at (42.75,5.20) {10};
\node[tck, anchor=north] at (47.25,5.20) {30};
\node[tck, anchor=north] at (51.75,5.20) {100};
\draw[frm] (36.00,6.00) rectangle ++(18.00,13.00);
\draw[green!50!black, solid, line width=0.8pt] (38.25,16.58) -- (42.75,14.14) -- (47.25,14.27) -- (51.75,14.11);
\fill[green!50!black, draw=white, line width=0.25pt] (38.25,16.58) circle (0.75);
\fill[green!50!black, draw=white, line width=0.25pt] (42.75,14.14) circle (0.75);
\fill[green!50!black, draw=white, line width=0.25pt] (47.25,14.27) circle (0.75);
\fill[green!50!black, draw=white, line width=0.25pt] (51.75,14.11) circle (0.75);
\draw[oursC, solid, line width=0.8pt] (38.25,11.67) -- (42.75,10.97) -- (47.25,10.91) -- (51.75,10.97);
\fill[oursC, draw=white, line width=0.25pt] (38.25,11.67) circle (0.75);
\fill[oursC, draw=white, line width=0.25pt] (42.75,10.97) circle (0.75);
\fill[oursC, draw=white, line width=0.25pt] (47.25,10.91) circle (0.75);
\fill[oursC, draw=white, line width=0.25pt] (51.75,10.97) circle (0.75);
\node[hdr, anchor=south] at (45.00,19.80) {IQ-1M indoor};
\draw[grd] (62.00,8.60) -- ++(18.00,0); \node[tck, anchor=east] at (61.20,8.60) {0.03};
\draw[grd] (62.00,13.80) -- ++(18.00,0); \node[tck, anchor=east] at (61.20,13.80) {0.05};
\draw[grd] (62.00,19.00) -- ++(18.00,0); \node[tck, anchor=east] at (61.20,19.00) {0.07};
\node[tck, anchor=north] at (64.25,5.20) {3};
\node[tck, anchor=north] at (68.75,5.20) {10};
\node[tck, anchor=north] at (73.25,5.20) {30};
\node[tck, anchor=north] at (77.75,5.20) {100};
\draw[frm] (62.00,6.00) rectangle ++(18.00,13.00);
\draw[green!50!black, solid, line width=0.8pt] (64.25,16.97) -- (68.75,16.27) -- (73.25,16.17) -- (77.75,16.06);
\fill[green!50!black, draw=white, line width=0.25pt] (64.25,16.97) circle (0.75);
\fill[green!50!black, draw=white, line width=0.25pt] (68.75,16.27) circle (0.75);
\fill[green!50!black, draw=white, line width=0.25pt] (73.25,16.17) circle (0.75);
\fill[green!50!black, draw=white, line width=0.25pt] (77.75,16.06) circle (0.75);
\draw[oursC, solid, line width=0.8pt] (64.25,14.97) -- (68.75,13.85) -- (73.25,13.64) -- (77.75,13.51);
\fill[oursC, draw=white, line width=0.25pt] (64.25,14.97) circle (0.75);
\fill[oursC, draw=white, line width=0.25pt] (68.75,13.85) circle (0.75);
\fill[oursC, draw=white, line width=0.25pt] (73.25,13.64) circle (0.75);
\fill[oursC, draw=white, line width=0.25pt] (77.75,13.51) circle (0.75);
\node[hdr, anchor=south] at (71.00,19.80) {IQ-1M outdoor};
\node[lbl, rotate=90, anchor=south] at (1.2,12.5) {median (m/s)};
\node[lbl, anchor=north] at (45,1.6) {IQ-1M training data used (\%)};
\begin{scope}[shift={(12.00,-4.80)}] \draw[oursC, solid, line width=0.9pt] (0,0) -- (5,0); \node[lbl, anchor=west, inner sep=0.5pt, text height=1.5ex, text depth=0.35ex] (lgde0) at (5.80,0) {\sys}; \end{scope}
\begin{scope}[shift={([xshift=4.5mm]lgde0.east)}] \draw[green!50!black, solid, line width=0.9pt] (0,0) -- (5,0); \node[lbl, anchor=west, inner sep=0.5pt, text height=1.5ex, text depth=0.35ex] (lgde1) at (5.80,0) {Regressor}; \end{scope}
\end{tikzpicture}
  \caption{Validation error against the percentage of IQ-1M training data used.}
  \label{fig:dataeff}
  \Description{Validation error against training-data percentage for ReDO and the regressor on three IQ-1M configurations; ReDO is flat from 10 percent onwards and below the regressor.}
\end{figure}

\textbf{Data efficiency.} We train \sys and the regressor on the first 3\%, 10\%, 30\% and 100\% of every IQ-1M training trace (Fig.~\ref{fig:dataeff}). \sys saturates at 10\%. On the bicycle it reaches 0.075\,m/s with 10\% and 0.074\,m/s with all data, and it already beats the regressor trained on all data, which reaches 0.102\,m/s. With 3\% of the data \sys matches that regressor on the bicycle and is better indoors and outdoors.

\subsection{Velocity Posterior}
\label{sec:eval:rq2}

\begin{figure}[t]
  \centering
  \begin{tikzpicture}[paperfig, x=1mm, y=1.25mm]
\fill[black!7] (45.00,6.00) rectangle (57.00,28.00);
\node[tck, text=black!55] at (51.00,25.80) {66\% of GRT training};
\draw[grd] (9.00,6.00) -- ++(60.00,0); \node[tck, anchor=east] at (8.20,6.00) {-10};
\draw[grd] (9.00,11.50) -- ++(60.00,0); \node[tck, anchor=east] at (8.20,11.50) {-5};
\draw[black!35] (9.00,17.00) -- ++(60.00,0); \node[tck, anchor=east] at (8.20,17.00) {+0};
\draw[grd] (9.00,22.50) -- ++(60.00,0); \node[tck, anchor=east] at (8.20,22.50) {+5};
\draw[grd] (9.00,28.00) -- ++(60.00,0); \node[tck, anchor=east] at (8.20,28.00) {+10};
\node[tck, anchor=north] at (15.00,5.20) {0.4};
\node[tck, anchor=north] at (27.00,5.20) {0.6};
\node[tck, anchor=north] at (39.00,5.20) {0.8};
\node[tck, anchor=north] at (51.00,5.20) {1};
\node[tck, anchor=north] at (63.00,5.20) {1.2};
\draw[frm] (9.00,6.00) rectangle ++(60.00,22.00);
\draw[passC, dashed, line width=0.7pt] (15.00,21.72) -- (27.00,17.88) -- (39.00,19.29) -- (51.00,16.04) -- (63.00,13.54);
\fill[passC, draw=white, line width=0.25pt] (15.00,21.72) circle (0.7);
\fill[passC, draw=white, line width=0.25pt] (27.00,17.88) circle (0.7);
\fill[passC, draw=white, line width=0.25pt] (39.00,19.29) circle (0.7);
\fill[passC, draw=white, line width=0.25pt] (51.00,16.04) circle (0.7);
\fill[passC, draw=white, line width=0.25pt] (63.00,13.54) circle (0.7);
\draw[black!60, solid, line width=0.7pt] (15.00,25.89) -- (27.00,22.62) -- (39.00,22.38) -- (51.00,16.75) -- (63.00,11.21);
\fill[black!60, draw=white, line width=0.25pt] (15.00,25.89) circle (0.7);
\fill[black!60, draw=white, line width=0.25pt] (27.00,22.62) circle (0.7);
\fill[black!60, draw=white, line width=0.25pt] (39.00,22.38) circle (0.7);
\fill[black!60, draw=white, line width=0.25pt] (51.00,16.75) circle (0.7);
\fill[black!60, draw=white, line width=0.25pt] (63.00,11.21) circle (0.7);
\draw[baseC, solid, line width=0.7999999999999999pt] (15.00,27.27) -- (27.00,23.36) -- (39.00,19.20) -- (51.00,14.46) -- (63.00,10.51);
\fill[baseC, draw=white, line width=0.25pt] (15.00,27.27) circle (0.7);
\fill[baseC, draw=white, line width=0.25pt] (27.00,23.36) circle (0.7);
\fill[baseC, draw=white, line width=0.25pt] (39.00,19.20) circle (0.7);
\fill[baseC, draw=white, line width=0.25pt] (51.00,14.46) circle (0.7);
\fill[baseC, draw=white, line width=0.25pt] (63.00,10.51) circle (0.7);
\draw[green!50!black, solid, line width=0.7pt] (15.00,21.70) -- (27.00,16.81) -- (39.00,20.13) -- (51.00,17.51) -- (63.00,14.68);
\fill[green!50!black, draw=white, line width=0.25pt] (15.00,21.70) circle (0.7);
\fill[green!50!black, draw=white, line width=0.25pt] (27.00,16.81) circle (0.7);
\fill[green!50!black, draw=white, line width=0.25pt] (39.00,20.13) circle (0.7);
\fill[green!50!black, draw=white, line width=0.25pt] (51.00,17.51) circle (0.7);
\fill[green!50!black, draw=white, line width=0.25pt] (63.00,14.68) circle (0.7);
\draw[oursC, solid, line width=1.0pt] (15.00,20.32) -- (27.00,17.46) -- (39.00,18.48) -- (51.00,16.79) -- (63.00,15.14);
\fill[oursC, draw=white, line width=0.25pt] (15.00,20.32) circle (0.7);
\fill[oursC, draw=white, line width=0.25pt] (27.00,17.46) circle (0.7);
\fill[oursC, draw=white, line width=0.25pt] (39.00,18.48) circle (0.7);
\fill[oursC, draw=white, line width=0.25pt] (51.00,16.79) circle (0.7);
\fill[oursC, draw=white, line width=0.25pt] (63.00,15.14) circle (0.7);
\begin{scope}[shift={(2.00,-3.00)}] \draw[oursC, solid, line width=1.1pt] (0,0) -- (3.6,0); \node[lbl, anchor=west, inner sep=0.5pt, text height=1.5ex, text depth=0.35ex] (lgb0) at (4.40,0) {\sys}; \end{scope}
\begin{scope}[shift={([xshift=2.4mm]lgb0.east)}] \draw[green!50!black, solid, line width=1.1pt] (0,0) -- (3.6,0); \node[lbl, anchor=west, inner sep=0.5pt, text height=1.5ex, text depth=0.35ex] (lgb1) at (4.40,0) {Regressor}; \end{scope}
\begin{scope}[shift={([xshift=2.4mm]lgb1.east)}] \draw[baseC, solid, line width=1.1pt] (0,0) -- (3.6,0); \node[lbl, anchor=west, inner sep=0.5pt, text height=1.5ex, text depth=0.35ex] (lgb2) at (4.40,0) {GRT}; \end{scope}
\begin{scope}[shift={([xshift=2.4mm]lgb2.east)}] \draw[black!60, solid, line width=1.1pt] (0,0) -- (3.6,0); \node[lbl, anchor=west, inner sep=0.5pt, text height=1.5ex, text depth=0.35ex] (lgb3) at (4.40,0) {Radarize}; \end{scope}
\begin{scope}[shift={([xshift=2.4mm]lgb3.east)}] \draw[passC, dashed, line width=1.1pt] (0,0) -- (3.6,0); \node[lbl, anchor=west, inner sep=0.5pt, text height=1.5ex, text depth=0.35ex] (lgb4) at (4.40,0) {DSW}; \end{scope}
\node[lbl, rotate=90, anchor=south] at (3.40,17.00) {speed bias (cm/s)};
\node[lbl, anchor=north] at (39.00,2.60) {true speed (m/s)};
\end{tikzpicture}
  \caption{Median speed bias per true-speed bin on the IQ-1M indoor test set.}
  \label{fig:bias}
  \Description{Median speed bias against true speed for five methods; GRT and the Radarize network slope from positive to negative, ReDO stays near zero.}
\end{figure}
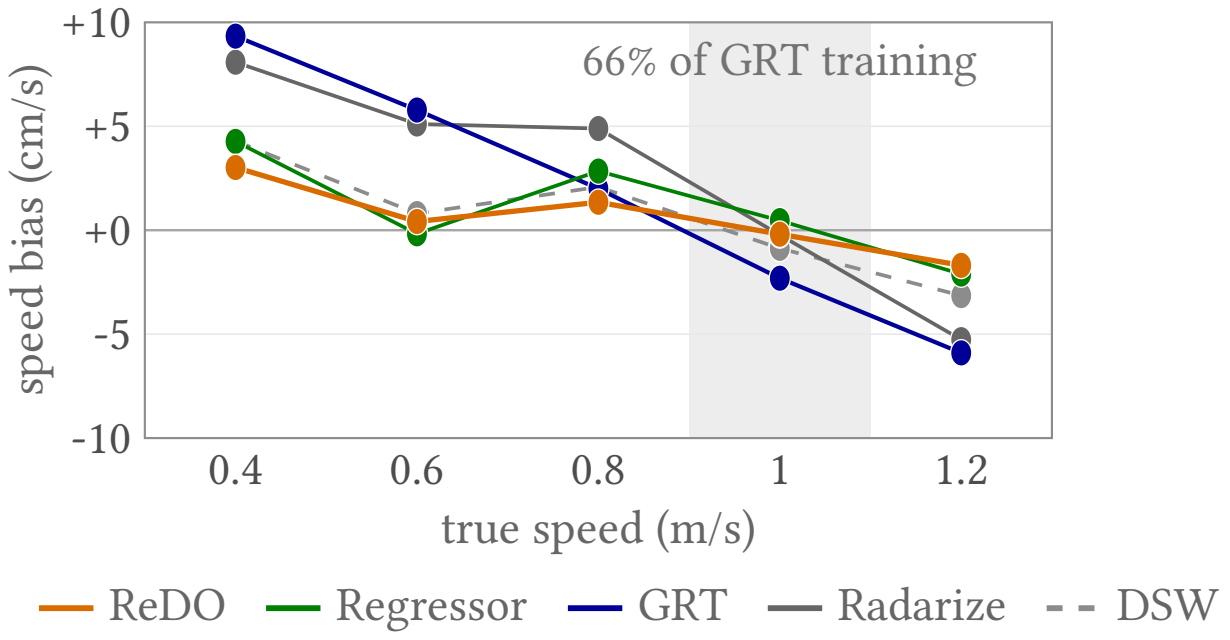

\textbf{Bias towards the training distribution.} GRT's indoor estimates are biased towards the 0.9--1.1\,m/s that hold 66\% of its training frames, by $+9$\,cm/s at slow and $-6$\,cm/s at fast walking. The retrained Radarize network shows the same bias, $+8$ and $-5$\,cm/s, and the regressor a weaker one, $+4$ and $-2$\,cm/s. The median bias of \sys stays between $-1.7$ and $+3.0$\,cm/s in every speed bin (Fig.~\ref{fig:bias}). A linear fit over speed separates this bias from an effect common to all methods. Every method over-estimates slightly at low speed, because noise in either velocity component lengthens the estimated vector, so DSW, which has no learned parameters, also has a slope of $-8$\,cm/s per m/s. GRT and the Radarize network fall by 19 and 16\,cm/s per m/s, about twice as steeply, and \sys falls by 5, within this common slope.

\textbf{Competing hypotheses.} The posterior keeps standstill and motion as separate modes. In sideways-walking frames the first pass often selects the standstill mode, and the refinement corrects it (P3, Fig.~\ref{fig:refine_cases}).

\subsection{Doppler Aliasing}
\label{sec:eval:rq3}
\begin{figure}[t]
  \centering
  \input{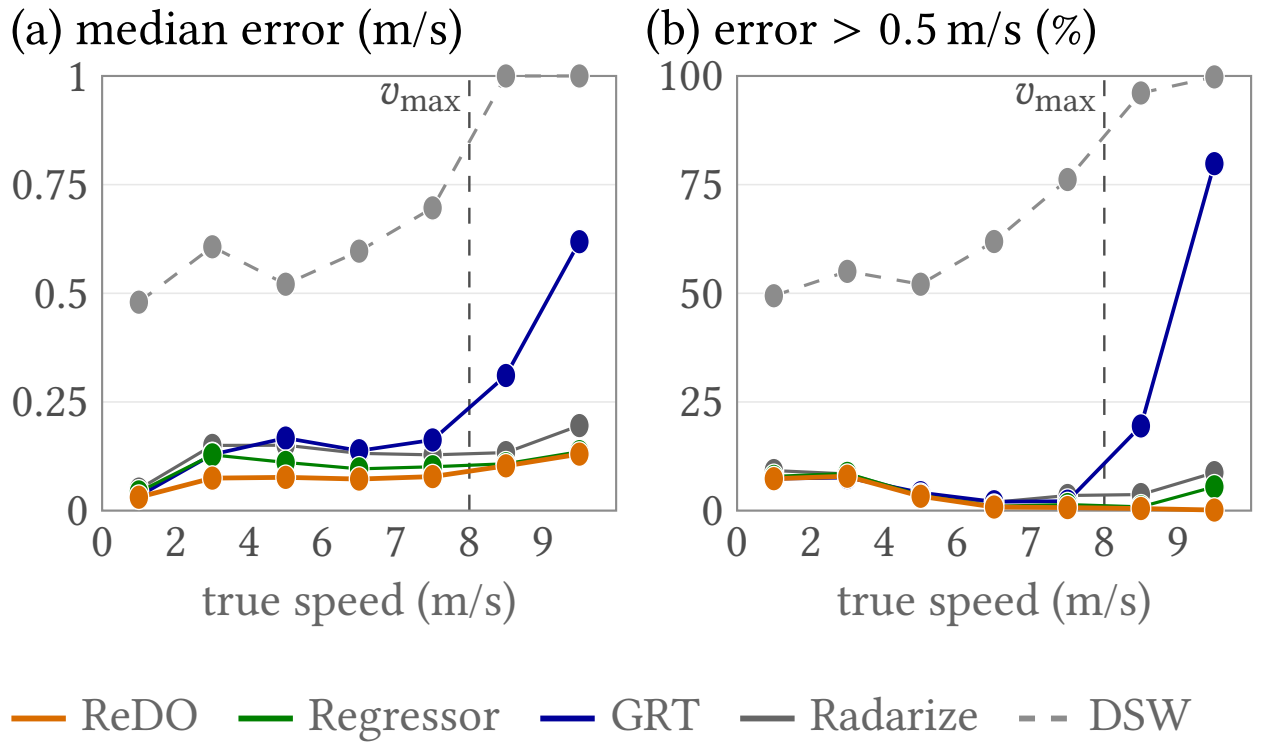}
  \caption{Doppler aliasing on the IQ-1M bicycle test set.}
  \label{fig:wrap}
  \Description{Median error and percentage of large errors against true speed on the bicycle; GRT and DSW fail above the unambiguous velocity while ReDO stays flat.}
\end{figure}
\begin{figure*}[t]
  \centering
  \input{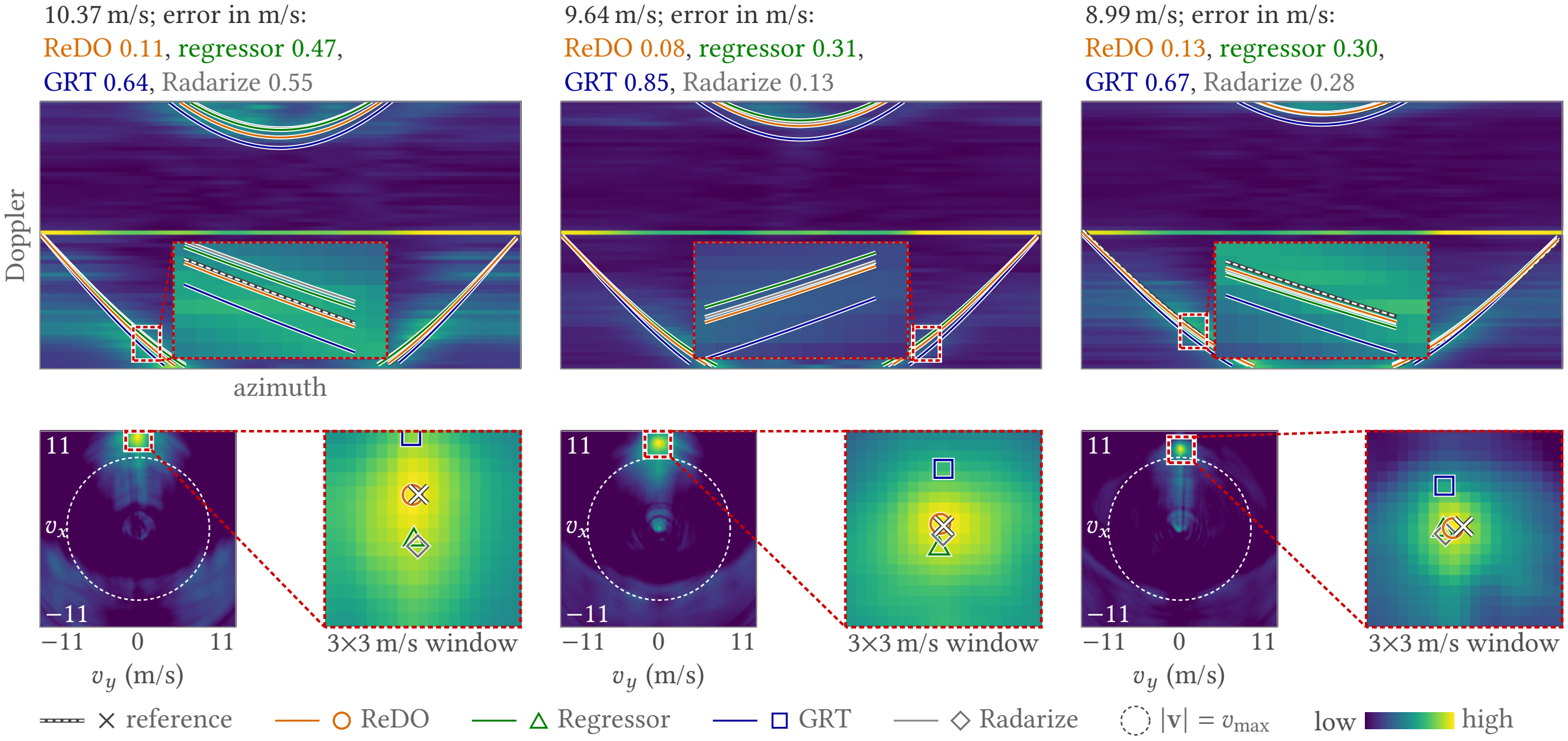}
  \caption{Bicycle test frames above $v_{\max}$, with the spectra and the ridges of the estimates on top and the posterior of \sys below.}
  \label{fig:alias}
  \Description{Three bicycle frames above the unambiguous velocity: spectra with aliased ridges and zoomed sections of the ridge, and ReDO's velocity posterior with a zoomed window around the reference.}
\end{figure*}
On the bicycle 7.8\% of the test frames exceed $v_{\max}=7.98$\,m/s. Ridge voting models the aliasing, so the posterior peak stays at the true velocity above $v_{\max}$. Between 8 and 9\,m/s the error of \sys exceeds 0.5\,m/s on 0.5\% of the frames and above 9\,m/s on 0.1\%, with median errors of 0.10 and 0.13\,m/s (Fig.~\ref{fig:wrap}). The regressor fails on 0.9\% and 5.5\% of these frames, the Radarize network on 3.7\% and 8.7\%, GRT on 19\% and 79\%, and DSW on 96\% and 100\%. Fig.~\ref{fig:alias} shows three such frames.

\subsection{Physics-Guided Refinement}
\label{sec:eval:refine}
\begin{figure*}[t]
  \centering
  \input{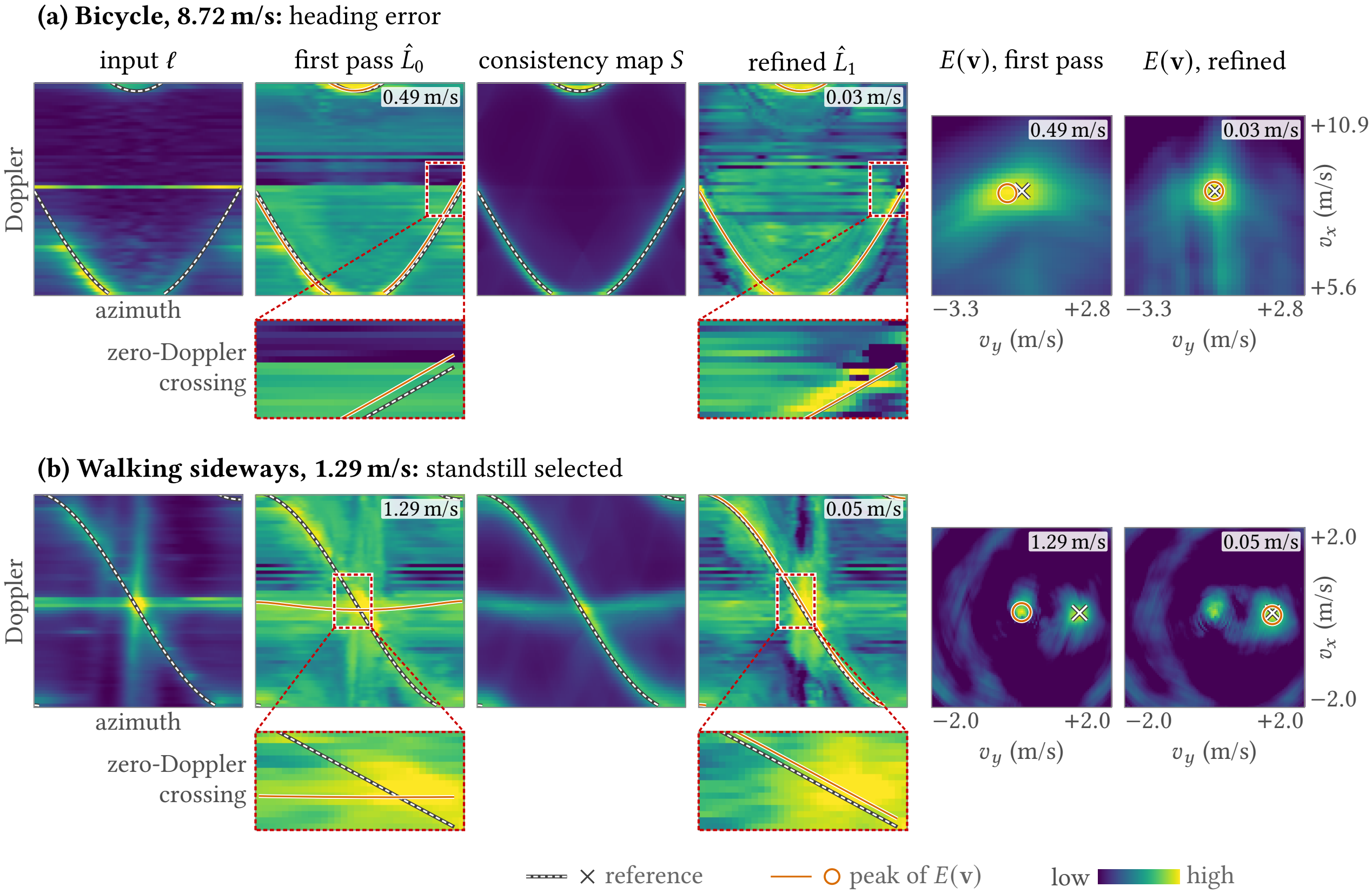}
  \caption{The refinement step on two validation frames. The corner values are the errors of the estimates, and each heat map is normalized on its own.}
  \label{fig:refine_cases}
  \Description{Evidence maps before and after the refinement step for a bicycle frame and a sideways-walking frame, with zooms at the zero-Doppler crossing and the velocity likelihoods.}
\end{figure*}
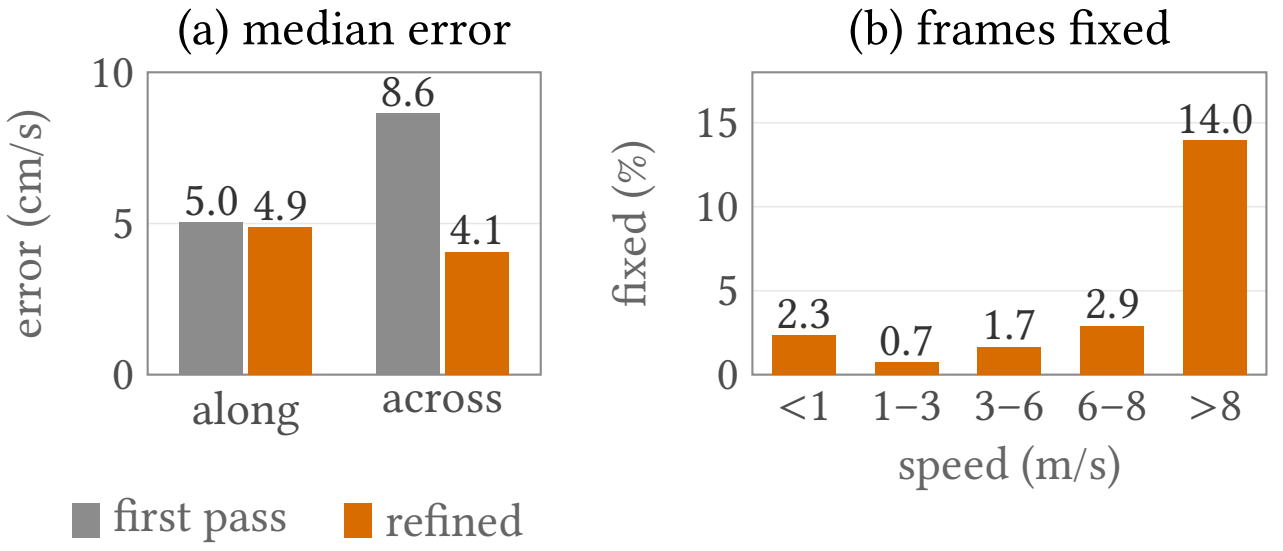
\begin{figure}[t]
  \centering
  \begin{tikzpicture}[paperfig, x=1mm, y=1.25mm]
\draw[grd] (9.00,7.00) -- ++(26.00,0); \node[tck, anchor=east] at (8.20,7.00) {0};
\draw[grd] (9.00,15.00) -- ++(26.00,0); \node[tck, anchor=east] at (8.20,15.00) {5};
\draw[grd] (9.00,23.00) -- ++(26.00,0); \node[tck, anchor=east] at (8.20,23.00) {10};
\draw[frm] (9.00,7.00) rectangle ++(26.00,16.00);
\fill[passC] (11.12,7.00) rectangle ++(4.20,8.07);
\node[tck, anchor=south, text=black!80] at (13.22,15.37) {5.0};
\fill[oursC] (15.67,7.00) rectangle ++(4.20,7.79);
\node[tck, anchor=south, text=black!80] at (17.77,15.09) {4.9};
\node[tck, anchor=north, align=center] at (15.50,6.20) {along};
\fill[passC] (24.12,7.00) rectangle ++(4.20,13.84);
\node[tck, anchor=south, text=black!80] at (26.23,21.14) {8.6};
\fill[oursC] (28.67,7.00) rectangle ++(4.20,6.50);
\node[tck, anchor=south, text=black!80] at (30.77,13.80) {4.1};
\node[tck, anchor=north, align=center] at (28.50,6.20) {across};
\node[lbl, rotate=90, anchor=south] at (3.00,15.00) {error (cm/s)};
\node[hdr, anchor=south] at (22.0,23.60) {(a) median error};
\draw[grd] (49.00,7.00) -- ++(34.00,0); \node[tck, anchor=east] at (48.20,7.00) {0};
\draw[grd] (49.00,11.44) -- ++(34.00,0); \node[tck, anchor=east] at (48.20,11.44) {5};
\draw[grd] (49.00,15.89) -- ++(34.00,0); \node[tck, anchor=east] at (48.20,15.89) {10};
\draw[grd] (49.00,20.33) -- ++(34.00,0); \node[tck, anchor=east] at (48.20,20.33) {15};
\draw[frm] (49.00,7.00) rectangle ++(34.00,16.00);
\fill[oursC] (50.30,7.00) rectangle ++(4.20,2.07);
\node[tck, anchor=south, text=black!80] at (52.40,9.37) {2.3};
\node[tck, anchor=north, align=center] at (52.40,6.20) {$<$1};
\fill[oursC] (57.10,7.00) rectangle ++(4.20,0.65);
\node[tck, anchor=south, text=black!80] at (59.20,7.95) {0.7};
\node[tck, anchor=north, align=center] at (59.20,6.20) {1--3};
\fill[oursC] (63.90,7.00) rectangle ++(4.20,1.48);
\node[tck, anchor=south, text=black!80] at (66.00,8.78) {1.7};
\node[tck, anchor=north, align=center] at (66.00,6.20) {3--6};
\fill[oursC] (70.70,7.00) rectangle ++(4.20,2.59);
\node[tck, anchor=south, text=black!80] at (72.80,9.89) {2.9};
\node[tck, anchor=north, align=center] at (72.80,6.20) {6--8};
\fill[oursC] (77.50,7.00) rectangle ++(4.20,12.41);
\node[tck, anchor=south, text=black!80] at (79.60,19.71) {14.0};
\node[tck, anchor=north, align=center] at (79.60,6.20) {$>$8};
\node[lbl, rotate=90, anchor=south] at (43.00,15.00) {fixed (\%)};
\node[hdr, anchor=south] at (66.0,23.60) {(b) frames fixed};
\node[lbl, anchor=north] at (66.0,3.60) {speed (m/s)};
\fill[passC] (4.0,-1.6) rectangle ++(1.8,1.8); \node[lbl, anchor=west] at (6.3,-0.7) {first pass};
\fill[oursC] (22.0,-1.6) rectangle ++(1.8,1.8); \node[lbl, anchor=west] at (24.3,-0.7) {refined};
\end{tikzpicture}
  \caption{Effect of the refinement step on the bicycle test set.}
  \label{fig:refine_heading}
  \Description{Bar charts: the refinement reduces the cross-track error but not the along-track error, and fixes more frames at higher speed.}
\end{figure}
Section~\ref{sec:formulation} predicts five effects of the refinement step, P1 to P5. We test them in turn with the ablation in Table~\ref{tab:ablation} and the frames in Figs.~\ref{fig:refine_cases} and~\ref{fig:refine_heading}. The ablation in Table~\ref{tab:ablation} changes one component of \sys at a time and trains every variant for one epoch with identical data. \sys w/o refinement is trained without the refinement step, in the same run on the same batches. Two refinement steps repeat the step with shared weights.

\begin{table}[t]
  \centering\large
  \caption{Ablation, median error in m/s on the IQ-1M validation split.}
  \label{tab:ablation}
  \setlength{\tabcolsep}{1.6pt}
  \begin{tabular}{lrccc}
    \toprule
    & Params & Bicycle & Indoor & Outdoor\\
    \midrule
    \textbf{\sys} & 33k & 0.074 & \textbf{0.039} & \textbf{0.049}\\
    \midrule
    \multicolumn{5}{l}{\emph{First pass}}\\
    \quad training-free evidence & n/a & 0.197 & 0.061 & 0.083\\
    \quad regression head & 305k & 0.102 & 0.051 & 0.059\\
    \quad w/o refinement & 17k & 0.085 & 0.040 & 0.052\\
    \midrule
    \multicolumn{5}{l}{\emph{Refinement}}\\
    \quad w/o consistency map & 33k & 0.085 & 0.041 & 0.052\\
    \quad training-free map & 17k & 0.080 & \textbf{0.039} & 0.050\\
    \quad per-cell update & 17k & 0.082 & \textbf{0.039} & 0.050\\
    \quad two refinement steps & 33k & \textbf{0.072} & \textbf{0.039} & \textbf{0.049}\\
    \midrule
    \multicolumn{5}{l}{\emph{Capacity}}\\
    \quad 32 channels & 132k & 0.075 & \textbf{0.039} & 0.050\\
    \bottomrule
  \end{tabular}
\end{table}

\textbf{P1, heading.} Against the first-pass output of \sys, on all 99k moving frames of the bicycle test set, the refinement lowers the median cross-track error from 0.086 to 0.041\,m/s, which reduces the heading error from $0.87^\circ$ to $0.39^\circ$. The along-track error changes only from 0.050 to 0.049\,m/s (Fig.~\ref{fig:refine_heading}a).

\textbf{P2, speed.} Against \sys w/o refinement, the step lowers the bicycle error by 13\% and the walking errors by 2--6\%. At walking speed the residual heading error of about $1.2^\circ$ corresponds to 2\,cm/s. We call a frame fixed when the step brings its error from above 0.3\,m/s to at most 0.3\,m/s. On the bicycle test set the step fixes 14.0\% of the frames above 8\,m/s and 2.9\% at 6--8\,m/s, against at most 2.3\% below 6\,m/s, and it fixes 13 times as many frames as it breaks (Fig.~\ref{fig:refine_heading}b).

\textbf{P3, sideways walking.} When the true ridge crosses the zero-Doppler line inside the field of view, the first pass can select standstill. Of the 22 indoor validation frames the refinement fixes, 21 come from sideways walking, and in 16 of them the first pass had picked standstill (Fig.~\ref{fig:refine_cases}, bottom). The same failure accounts for 2.2\% of the 3,269 frames fixed on the bicycle test set.

\textbf{P4, one step.} A second refinement step adds only 0.002\,m/s and leaves walking unchanged (Table~\ref{tab:ablation}). The first-pass heading error of $0.9^\circ$ on the bicycle is well below the $2^\circ$ width of the zero-Doppler crossing.

\textbf{P5, back-projection.} \sys w/o consistency map, with the same parameters, receives $x$ and $\hat L_0$ but not $S$ and remains at the 0.085\,m/s of \sys w/o refinement, so the gain comes from the map itself. A map computed from the training-free evidence recovers about half of the gain at 0.080\,m/s. The update also needs a neighborhood, since a per-cell update with $1\times1$ convolutions reaches only 0.082\,m/s.

\subsection{Cross-Dataset Generalization}
\label{sec:eval:cross}

\textbf{Setup.} The three public datasets differ in their waveform (Table~\ref{tab:datasets}). The Doppler bin of Radarize is three times that of IQ-1M indoors and of ColoRadar, and the frame rates are 30, 20 and 10\,Hz. A model trained on one dataset runs on the test frames of the other two without retraining or fine-tuning. Ridge voting uses the geometry constants of the target configuration, calibrated with the reference velocities of its training sequences (\S\ref{sec:design:cal}), while the network weights stay frozen, and the regressor receives the coordinates computed from the same constants. GRT and the Radarize network have no geometry input and run as trained, with Doppler-bin outputs converted at the resolution of the target. The Radarize models are those of fold~0.
\begin{table*}[t]
  \centering\large
  \caption{Cross-dataset generalization: median / mean error in m/s / percentage above 0.5\,m/s on the test frames of the target dataset, with no retraining.}
  \label{tab:cross}
  \begin{tabular}{llcccc}
    \toprule
    Trained on & Tested on & Radarize net & GRT & Regressor & \sys\\
    \midrule
    IQ-1M & Radarize & 0.218 / 0.273 / 14.6\% & 0.448 / 0.514 / 43.9\% & 0.253 / 0.251 / \textbf{1.3\%} & \textbf{0.062} / \textbf{0.127} / 6.3\%\\
    IQ-1M & ColoRadar & 0.463 / 0.489 / 45.1\% & 0.515 / 0.442 / 53.2\% & 0.259 / 0.244 / 2.9\% & \textbf{0.073} / \textbf{0.094} / \textbf{0.4\%}\\
    \midrule
    Radarize & IQ-1M walk & 0.269 / 0.296 / 10.0\% & 0.970 / 0.878 / 91.8\% & 0.222 / 0.229 / \textbf{2.1\%} & \textbf{0.075} / \textbf{0.226} / 14.1\%\\
    Radarize & IQ-1M bicycle & 5.134 / 4.627 / 90.0\% & 4.345 / 4.090 / 91.2\% & 5.612 / 4.939 / 89.5\% & \textbf{0.450} / \textbf{2.702} / \textbf{45.3\%}\\
    Radarize & ColoRadar & 0.438 / 0.478 / 41.4\% & 0.813 / 0.683 / 72.3\% & 0.330 / \textbf{0.327} / \textbf{7.6\%} & \textbf{0.228} / 0.430 / 24.0\%\\
    \midrule
    ColoRadar & Radarize & 0.243 / 0.347 / 16.6\% & 0.179 / 0.204 / 3.3\% & \textbf{0.147} / \textbf{0.164} / \textbf{0.7\%} & 0.174 / 0.362 / 29.9\%\\
    ColoRadar & IQ-1M walk & 0.435 / 0.709 / 44.0\% & 0.316 / 0.412 / 32.7\% & 0.273 / 0.315 / 11.5\% & \textbf{0.061} / \textbf{0.083} / \textbf{1.1\%}\\
    ColoRadar & IQ-1M bicycle & 7.393 / 6.310 / 91.8\% & 4.744 / 4.268 / 90.5\% & 4.571 / 4.092 / 94.5\% & \textbf{0.276} / \textbf{0.410} / \textbf{13.8\%}\\
    \bottomrule
  \end{tabular}
\end{table*}

\textbf{End-to-end networks.} On walking data off their own dataset (Table~\ref{tab:cross}), the median error of GRT is 0.18--0.97\,m/s and that of the Radarize network 0.22--0.46\,m/s, against 0.04--0.08\,m/s on their own data (Table~\ref{tab:main}). The error is mostly in the speed scale, which these networks learn from the waveform of their training data. The headings stay within $2$--$18^\circ$, but GRT trained on IQ-1M predicts half of the true speed on ColoRadar and 0.30 of it on Radarize, and GRT trained on Radarize predicts 0.20--0.40 of it on the other two datasets. The regressor, which reads the Doppler and azimuth coordinates of the target as input, has a median error of 0.15--0.33\,m/s. \sys has the lowest median error of the learned methods in five of the six walking pairs, because ridge voting applies the geometry of the target exactly.

\textbf{Bicycle speeds.} The ColoRadar and Radarize models have seen only walking speeds of at most 2.4\,m/s. On the IQ-1M bicycle test set, with speeds up to 11\,m/s and Doppler aliasing, \sys runs on the bicycle velocity grid, which enters only $A$. On moving frames its estimated speed is 0.97--0.98 of the reference, with median errors of 0.28 and 0.45\,m/s against 0.073\,m/s for the IQ-1M model. The regressor, GRT and the Radarize network predict 9--30\% of the reference speed, with median errors of 4.3--7.4\,m/s.

\textbf{Between ColoRadar and IQ-1M.} ColoRadar and the walking data of IQ-1M differ in chirp count, unambiguous velocity and frame rate. The Doppler bin is 0.038\,m/s on ColoRadar and IQ-1M indoors and 0.056\,m/s on IQ-1M outdoors. Between them \sys keeps a low error. Trained on ColoRadar its median error on IQ-1M is 6.1\,cm/s, against 3.6\,cm/s for the IQ-1M model, and trained on IQ-1M its median error on ColoRadar is 7.3\,cm/s, against 6.2\,cm/s, with gross errors on 1.1\% and 0.4\% of the frames. The 1.1\% consists of 2.2\% indoors and 0.3\% outdoors. The median error of the regressor is three to five times higher in the same pairs.

\textbf{Why the evidence transfers.} Since ridge voting is fixed, a transfer succeeds only if the learned evidence still marks the static-world ridge on the new radar. We measure this as the mean evidence along the ridge of the reference velocity, in standard deviations of the evidence map, on 240 randomly drawn moving ColoRadar test frames. The ColoRadar model scores 2.0 and the IQ-1M model 1.6 in the median, so the IQ-1M evidence marks the ridge almost as clearly. The Radarize model scores $-0.1$, and the zero-Doppler line collects more evidence than the true ridge on 51\% of the frames.

\textbf{Transfer from and to Radarize.} Radarize has 32 chirps per frame, zero-padded to 128 Doppler rows, so every structure in its spectrum is spread along Doppler. Its spectral autocorrelation along Doppler falls to one half after 17 rows, against 11 on ColoRadar and 7 on IQ-1M. The evidence of the Radarize model therefore favors the zero-Doppler line on ColoRadar frames, and the mode of the posterior lies at standstill. Of the gross errors in the four walking pairs with Radarize, 48--91\% are frames in which \sys reports less than 0.2\,m/s while the platform moves. \sys has the lowest median error of the learned methods in three of these four pairs, but 6--30\% of its frames are gross errors, against 0.7--7.6\% for the regressor.

Fixed ridge voting removes the dependence of the geometry and the speed scale on the radar configuration. What remains is the dependence of the learned evidence on the appearance of the spectrum. It is small between ColoRadar and IQ-1M, although their chirp counts differ by a factor of two, and raises the rate of gross errors from and to Radarize, whose spectra are spread along Doppler. DSW has no learned parameters and needs no transfer. Its median error is 0.052\,m/s on Radarize, 0.075\,m/s on IQ-1M walking, 0.640\,m/s on the bicycle and 0.083\,m/s on ColoRadar. The transferred \sys is more accurate between ColoRadar and IQ-1M and on the bicycle, equal from Radarize to IQ-1M walking, and less accurate in the other three pairs with Radarize.

\subsection{Zero-Shot Real-World Validation}
\label{sec:eval:deploy}
\begin{figure}[t]
  \centering
  \input{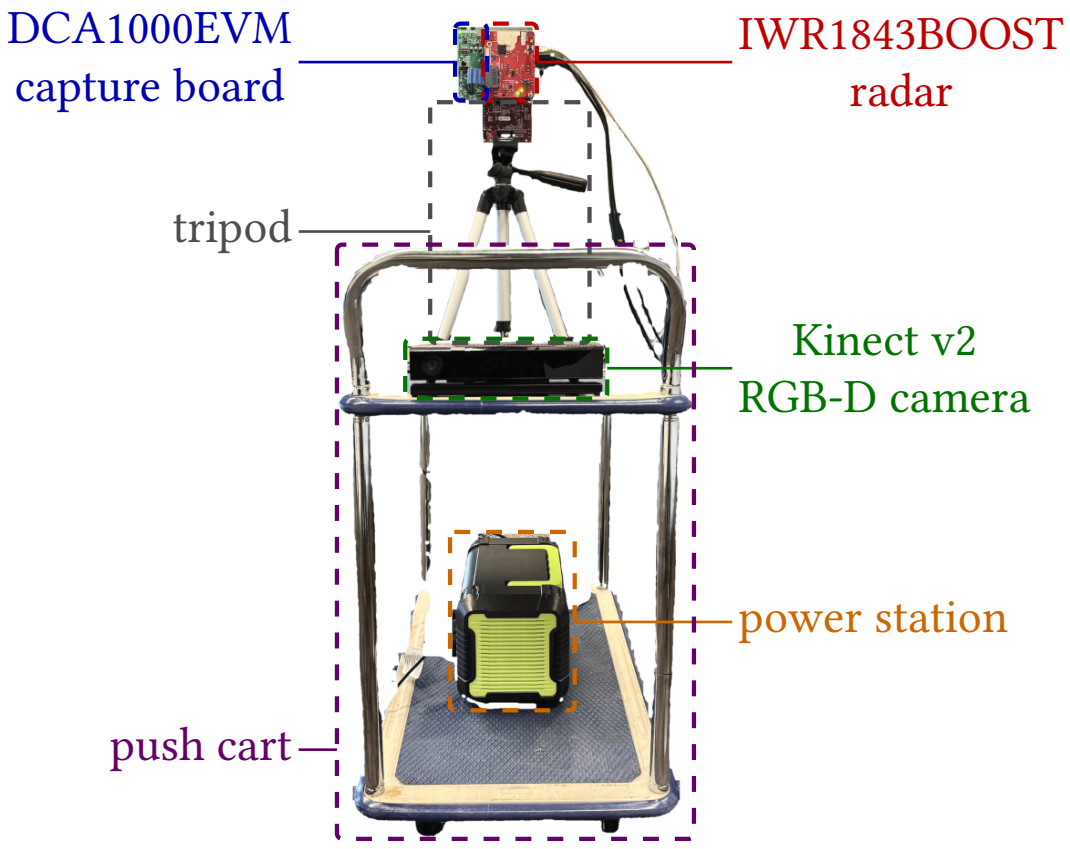}
  \caption{The self-collected platform.}
  \label{fig:rig}
  \Description{Photo of the push cart carrying the radar and capture board on a tripod, a Kinect v2 camera and a power station, with each part outlined.}
\end{figure}

\textbf{Platform.} The radar is a TI IWR1843BOOST evaluation board, the industrial counterpart of the AWR1843 used in IQ-1M and ColoRadar, with a DCA1000EVM that streams the raw ADC samples over Ethernet. A Kinect~v2 records RGB and depth images at 17--25\,Hz. Both are mounted on a tripod and a shelf of a push cart (Fig.~\ref{fig:rig}), powered by a portable power station, and logged by one laptop that time-stamps every radar and depth frame on its host clock.

\textbf{Waveform.} We configure the radar with the IQ-1M indoor waveform, with a 77\,GHz start frequency, a 67.0\,MHz/$\mu$s slope, 256 samples at 5\,Msps, 64 chirps for each of the three time-multiplexed transmitters and 20 frames per second. The Doppler resolution of 0.038\,m/s and the unambiguous velocity of 1.22\,m/s therefore match those of the training data in Table~\ref{tab:datasets}. The board and its antenna offsets, the mounting, the building and the reference are new to every model.

\textbf{Recordings.} We pushed the cart through the corridors of several floors of one building, at 0.3--1.1\,m/s with turns, starts and stops. The 12 recordings last 1.7--3.4\,min each, 29\,min and 35k radar frames in total.

\textbf{Protocol.} This experiment keeps the configuration of IQ-1M indoors and changes the hardware and the environment, so it complements \S\ref{sec:eval:cross}. The evaluation is zero-shot. Every model is the one trained on IQ-1M in \S\ref{sec:eval:setup}, and none is retrained or fine-tuned on this platform. IQ-1M shares the waveform of the platform, and its models also transfer best in \S\ref{sec:eval:cross}, with the lowest median error of \sys on both other datasets. The ridge-voting geometry of \sys comes from the waveform parameters alone, and all baselines run with the same IQ-1M models and settings.

\textbf{Reference.} The reference velocity comes from the camera. HorizonStream~\cite{cheng2026horizonstream} estimates the camera trajectory from the RGB stream at 10\,Hz, and point-to-plane ICP between Kinect depth frames 0.5--1.5\,s apart sets its metric scale in 4\,s windows. The planar speed is the central difference of this trajectory over $\pm3$ frames, median-filtered over 0.5\,s. On the steadiest 4\,s of each recording it varies by 3.0\,cm/s in the median, an upper bound on its noise during steady motion. One lag per recording aligns radar and camera on the shared host clock.
\begin{table}[t]
  \centering\large
  \caption{Zero-shot evaluation on 12 self-collected recordings, median and mean speed error in m/s and percentage of frames above 0.5\,m/s, the best of each group in bold.}
  \label{tab:deploy}
  \setlength{\tabcolsep}{4pt}
  \begin{tabular}{lccc}
    \toprule
    & Median & Mean & $>$0.5\,m/s\\
    \midrule
    \multicolumn{4}{l}{\emph{No learned parameters}}\\
    \quad CFAR + RANSAC & 0.101 & 0.268 & 9.6\%\\
    \quad RAVE & 0.093 & 0.346 & 7.8\%\\
    \quad DSW & \textbf{0.071} & \textbf{0.117} & \textbf{2.4\%}\\
    \midrule
    \multicolumn{4}{l}{\emph{Learned on IQ-1M}}\\
    \quad Radarize net & 0.199 & 0.320 & 16.0\%\\
    \quad GRT & 0.094 & 0.136 & 2.8\%\\
    \quad Regressor & 0.078 & \textbf{0.117} & \textbf{2.0\%}\\
    \quad \sys & \textbf{0.075} & 0.121 & 2.7\%\\
    \bottomrule
  \end{tabular}
\end{table}
\begin{figure}[t]
  \centering
  \input{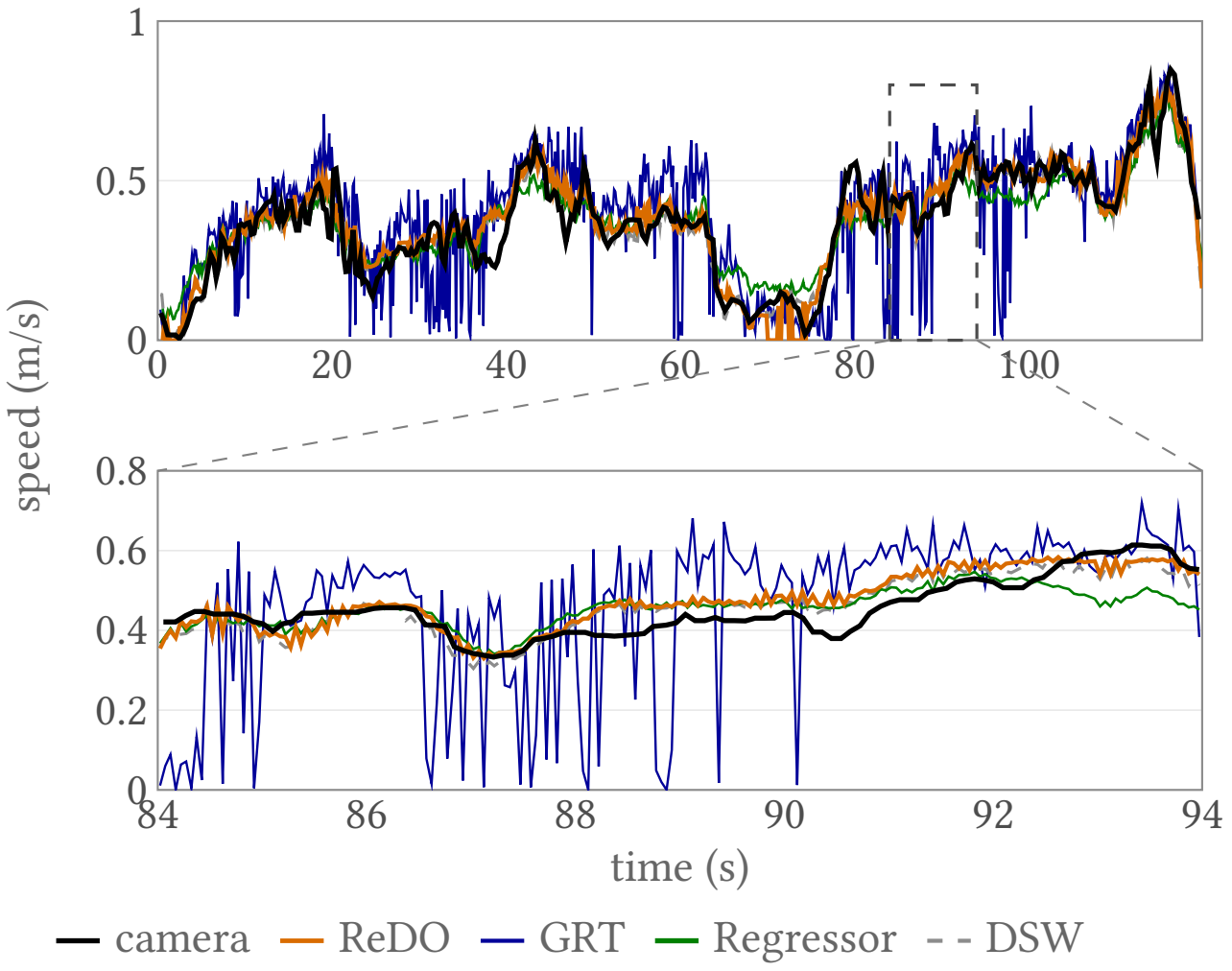}
  \caption{Speed over one whole self-collected recording, with the dashed 10\,s window enlarged below.}
  \label{fig:deploy}
  \Description{Speed over a two-minute recording and an enlarged ten-second window: the camera reference with ReDO, GRT, the regressor and DSW.}
\end{figure}

\textbf{Results.} The error in this experiment is that of the speed, $\bigl|\|\hat\vb\|-\|\vb\|\bigr|$, and the heading is not evaluated. Without any adaptation, \sys reaches a median error of 7.5\,cm/s (Table~\ref{tab:deploy}), the lowest median among the learned methods. The median error of GRT is 9.4\,cm/s, that of the regressor 7.8\,cm/s, and that of the Radarize network, which does not transfer to this platform, 19.9\,cm/s. \sys is more accurate than GRT and the Radarize network on all 12 recordings and than the regressor on 8. DSW reaches 7.1\,cm/s. A model trained only on public data thus comes within 0.4\,cm/s of the best least-squares method on new hardware. The differences between \sys, the regressor and DSW are well below the uncertainty of the reference, so the three are comparable. Fig.~\ref{fig:deploy} shows one whole recording. \sys and DSW follow the reference over the whole two minutes, and GRT drops towards zero many times, as the enlarged window shows.

\subsection{Model Size and Runtime}
\label{sec:eval:cost}
\sys has 33k parameters, 340 times fewer than the Radarize network and 410 times fewer than GRT, and needs 0.39--0.40G multiply-accumulates per frame on IQ-1M in its networks and ridge voting, about as many as the Radarize network and 110 times fewer than GRT. From the raw radar samples to the estimate, front end and inference together, it runs in 14--22\,ms per frame on four threads of an AMD EPYC 9354P, within the 50\,ms frame period of a 20\,Hz radar, against 13--33\,ms for the Radarize network and 292\,ms for GRT (Table~\ref{tab:runtime}). The two networks take about 4\,ms of this time, and ridge voting and back-projection over the full velocity grid, in a C/OpenMP kernel, take the rest. \sys trains from scratch on a single NVIDIA L4, without pre-training. Four times the parameters, with 32 channels in both networks, leave the error unchanged (Table~\ref{tab:ablation}).
\begin{table}[t]
  \centering\large
  \caption{Size and per-frame CPU time in ms on IQ-1M.}
  \label{tab:runtime}
  \setlength{\tabcolsep}{2.5pt}
  \begin{tabular}{lrrcc}
    \toprule
    Method & Params & MACs & Front end & Inference\\
    \midrule
    Radarize net & 11.2M & 417M & 3.2--23 & 9.6--9.9\\
    GRT (vel/small) & 13.5M & 43.2G & 6.5 & 286\\
    \sys & 33k & 0.39--0.40G & 1.3 & 13--21\\
    \bottomrule
  \end{tabular}
\end{table}

\section{Related Work and Discussion}
\label{sec:related}

\textbf{Ego-motion sensing.}
Cameras and lidar give accurate odometry~\cite{campos2021orbslam3,zhang2014loam} but degrade in darkness, smoke and fog, and scanning radar~\cite{adolfsson2023cfear} is heavy and costly. A single-chip mmWave radar is compact and low-cost, and its Doppler measures the ego-velocity directly in every frame.

\textbf{Radar ego-velocity from point clouds.} Appendix~\ref{app:related} compares these methods in a table.
The classical radar-only estimator relates the Doppler of each detected point to the platform velocity and solves the resulting linear system on a single scan, with RANSAC and least squares to reject moving objects~\cite{kellner2013instantaneous}. Single-chip radar odometry retains this front end~\cite{doer2020ekf,doer2021xrio} and changes its robust estimator, with a Cauchy cost in place of RANSAC~\cite{huang2024mrio}, density-based weighting of points~\cite{xiang2025vgcrio} and zero-velocity detection with a feasibility filter in RAVE~\cite{stironja2024rave}. Zeng et al.~\cite{zeng2023ambiguity} resolve the Doppler ambiguity of detected points jointly with the ego-motion, and RadarTrack~\cite{sen2025radartrack} measures speed from the inter-frame phase.
\sys uses no detection. Every cell of the spectrum contributes to every velocity hypothesis, so weak returns are kept and no cell is committed to one direction.

\textbf{Dense radar front ends.}
DBE~\cite{jiang2025dbe} uses raw ADC data and digital beamforming to produce better point clouds, but detection still determines which cells reach the estimator. DRO~\cite{legentil2025dro} registers dense intensity scans with Doppler, designed for mechanically scanning radar. DSW~\cite{babgei2026dsw} is the closest work to ours. It replaces detection on single-chip radar by dense soft per-cell weights computed from the angle-FFT beam power, and estimates the velocity by weighted least squares with an analytic covariance.
\sys keeps every cell unassigned and scores each velocity hypothesis by voting along its aliased ridge, learns the per-cell evidence, and remains accurate above the unambiguous Doppler velocity.

\textbf{Learned radar ego-velocity.}
BatMobility~\cite{sie2023batmobility} estimates ego-velocity from dense Doppler--angle heat maps without detection, and Radarize~\cite{sie2024radarize} trains translation and rotation networks on Doppler--azimuth images for odometry. GRT~\cite{huang2025grt} is a radar foundation model with an ego-motion head that takes the four-dimensional range--Doppler--azimuth--elevation spectrum, with phase, as input. SDDiff~\cite{wang2025sddiff} generates points and velocity with a diffusion model. 4DEgo~\cite{rai2023fourdego} regresses the velocity from range--azimuth--elevation heat maps of a cascade radar. RFWalk~\cite{song2026rfwalk} learns correspondences between range--azimuth frames without trajectory labels and uses Doppler as supervision.
These networks learn the Doppler geometry from data, so the learned model is tied to one radar and waveform, as DSW also notes, and the evaluated networks do not model the Doppler aliasing. UNRIO~\cite{huang2026unrio} combines learned per-azimuth Doppler values with a weighted least-squares solver, and \sys keeps a posterior over the full velocity grid. Lim and Lee~\cite{lim2020hough} apply a Hough transform to detected points to estimate the ego-velocity. \sys votes with dense learned evidence over the full velocity grid, like learned Hough voting~\cite{han2020deephough,qi2019votenet} and learned RANSAC~\cite{brachmann2017dsac,brachmann2019ngransac} in vision. It runs on another radar platform without retraining.

\textbf{Radar-inertial odometry.}
Radar ego-velocity is often fused with an IMU, either in an EKF that uses the velocity as a measurement~\cite{doer2020ekf,michalczyk2022tightly} or in a network~\cite{lu2020milliego,wang2025s3e}. CREVE~\cite{do2024creve} and EmoRI~\cite{ding2023emori} use the IMU to reject moving objects. A survey is given in~\cite{harlow2024newwave}. These back ends take the radar velocity and its covariance as input. \sys is radar-only and provides a posterior over the full velocity grid, which such a filter can use directly.

\textbf{Discussion.} Several directions build on \sys. First, \sys estimates the planar velocity because the arrays used here have only two rows of elements in elevation. Ridge voting extends directly to azimuth and elevation, and with a larger elevation aperture the same evidence network and voting give the full three-dimensional ego-velocity, which we will estimate next. Second, multi-PRF waveforms would make the aliased ridge more distinctive and allow a wider velocity grid. Third, \sys assumes that static reflectors provide most of the returns. In scenes dominated by moving objects, such as dense traffic, its posterior keeps the competing modes for a tracker or an IMU filter. Fourth, ridge voting is differentiable, so a self-supervised consistency loss with an IMU can replace the velocity labels, as S3E~\cite{wang2025s3e} does for its least-squares solver. Fifth, a configuration whose spectrum looks different, such as one with few chirps, calls for retraining or for training data from several configurations. Finally, ridge voting and back-projection are fixed sparse products that suit the on-chip DSP of single-chip radars, and we will run \sys in real time on the radar itself.

\section{Conclusion}
\label{sec:conclusion}
\sys estimates radar ego-velocity by learning per-cell Doppler evidence and inferring the velocity by fixed ridge voting. The geometry, the Doppler scale and the Doppler aliasing stay exact, and one physics-guided refinement step driven by back-projection corrects the evidence at the zero-Doppler crossings that carry the heading. \sys lowers the median error of the best published learned radar-only baseline by 19--50\% on three public datasets with 340 to 410 times fewer parameters. It keeps the rate of gross errors low under Doppler aliasing, has the lowest median error among the learned methods in seven of eight transfers between datasets without retraining, and runs zero-shot on a radar platform not seen in training.

\bibliographystyle{ACM-Reference-Format}
\bibliography{refs}

\appendix
\section{Notation}
\label{app:notation}
Tables~\ref{tab:notation} and~\ref{tab:notation2} list the symbols of \S\ref{sec:background}--\S\ref{sec:design}.
\begin{table}[H]
  \centering
  \caption{Notation.}
  \label{tab:notation}
  \setlength{\tabcolsep}{3pt}
  \begin{tabular}{@{}lp{0.78\columnwidth}@{}}
    \toprule
    Symbol & Meaning\\
    \midrule
    \multicolumn{2}{@{}l}{\emph{Spectrum and geometry}}\\
    $\ell(q,\theta)$ & log Doppler--azimuth spectrum of a frame\\
    $q$, $\theta$ & Doppler row and azimuth of a cell\\
    $k$, $k'$ & current frame and the frame 0.25\,s earlier\\
    $\vb=(v_x,v_y)$ & planar ego-velocity in the radar frame\\
    $V$, $\psi$ & speed and heading, $\vb=V(\cos\psi,\sin\psi)$\\
    $\ub(\theta)$ & unit vector towards azimuth $\theta$\\
    $v_r(\theta)$ & radial velocity of a static reflector at azimuth $\theta$\\
    $\lambda$, $T$ & wavelength and same-transmitter revisit time\\
    $v_{\max}$ & unambiguous radial velocity, $\lambda/(4T)$\\
    $N_c$, $\Delta v$ & chirps per transmitter and native Doppler resolution $2v_{\max}/N_c$\\
    $N_D$, $\delta_D$ & Doppler rows of the spectrum and their spacing $2v_{\max}/N_D$\\
    $s$ & calibrated Doppler scale\\
    $q_{\vb}(\theta)$, $R(\vb)$ & Doppler row of the ridge of $\vb$ at azimuth $\theta$, and the whole ridge\\
    $C(q,\theta)$ & Capon spectrum\\
    \bottomrule
  \end{tabular}
\end{table}
\begin{table}[H]
  \centering
  \caption{Notation, continued.}
  \label{tab:notation2}
  \setlength{\tabcolsep}{3pt}
  \begin{tabular}{@{}lp{0.78\columnwidth}@{}}
    \toprule
    Symbol & Meaning\\
    \midrule
    \multicolumn{2}{@{}l}{\emph{Inference}}\\
    $z(q,\theta)$ & cell label, static return or clutter\\
    $L$, $\hat L$ & per-cell log-likelihood ratio and its learned estimate\\
    $A$, $A^\top$ & ridge voting and back-projection\\
    $E(\vb)$ & ridge score of a velocity hypothesis\\
    $P$, $p$ & velocity posterior and label distribution\\
    $\tau$ & learned softmax temperature\\
    $Q(\vb)$, $Q(z)$ & mean-field factors\\
    $L_{\text{eff}}$, $f$ & effective evidence and cell update\\
    $S$ & consistency map, the back-projection of the posterior\\
    \midrule
    \multicolumn{2}{@{}l}{\emph{Networks}}\\
    $x$ & input channels, $\ell_k$ and $\ell_k-\ell_{k'}$\\
    $\hat L_0$, $\hat L_1$ & evidence of the first pass and after the refinement\\
    $P_0$, $P_1$ & posteriors from $\hat L_0$ and $\hat L_1$\\
    $g_\phi$ & refinement network\\
    $\hat\vb_k$ & estimate of frame $k$\\
    \midrule
    \multicolumn{2}{@{}l}{\emph{Error analysis}}\\
    $\delta v_\parallel$, $\delta v_\perp$ & along-track and cross-track velocity error\\
    $w(\theta)$ & weight of the ridge cell at azimuth $\theta$\\
    $I_\parallel$, $I_\perp$ & Fisher information of the two error components\\
    $\theta_c$, $\Delta\theta$ & azimuth of a zero-Doppler crossing and width of the zero-Doppler band\\
    \bottomrule
  \end{tabular}
\end{table}

\section{Comparison with Related Methods}
\label{app:related}
Table~\ref{tab:related} compares \sys with the radar ego-velocity and radar odometry methods of \S\ref{sec:related}.
\begin{table*}[t]
  \centering
  \caption{Radar ego-velocity and odometry methods. Geometry is fixed when the Doppler model is applied analytically and learned when a network regresses the motion. Aliasing marks methods that resolve Doppler aliasing. IMU marks systems that use an inertial sensor. -- marks properties not reported. D-A, R-A and R-A-E denote Doppler--azimuth, range--azimuth and range--azimuth--elevation.}
  \label{tab:related}
  \setlength{\tabcolsep}{5pt}
  \begin{tabular}{llllll}
    \toprule
    Method & Input & Geometry & Aliasing & IMU & Radar\\
    \midrule
    CFAR+RANSAC~\cite{kellner2013instantaneous} & points & fixed & -- & no & automotive\\
    EKF-RIO, x-RIO~\cite{doer2020ekf,doer2021xrio} & points & fixed & no & yes & single-chip\\
    RAVE~\cite{stironja2024rave} & points & fixed & no & no & several\\
    Zeng et al.~\cite{zeng2023ambiguity} & points & fixed & yes & no & --\\
    RadarTrack~\cite{sen2025radartrack} & points, phase & fixed & no & no & single-chip\\
    Huang et al.~\cite{huang2024mrio} & points & fixed & no & yes & cascade\\
    VGC-RIO~\cite{xiang2025vgcrio} & points & fixed & no & yes & automotive\\
    CREVE~\cite{do2024creve} & points & fixed & no & yes & single-chip\\
    EmoRI~\cite{ding2023emori} & points & fixed & no & yes & single-chip\\
    DBE~\cite{jiang2025dbe} & points from ADC & fixed & no & yes & single-chip\\
    DRO~\cite{legentil2025dro} & intensity scans & fixed & no & gyro & scanning\\
    DSW~\cite{babgei2026dsw} & dense spectrum & fixed & no & yes & single-chip\\
    S3E~\cite{wang2025s3e} & R-A spectrum & fixed & no & yes & single-chip\\
    milliEgo~\cite{lu2020milliego} & points & learned & no & yes & single-chip\\
    BatMobility~\cite{sie2023batmobility} & D-A spectrum & learned & no & no & single-chip\\
    Radarize~\cite{sie2024radarize} & D-A spectrum & learned & no & no & single-chip\\
    GRT~\cite{huang2025grt} & 4D spectrum & learned & no & no & single-chip\\
    UNRIO~\cite{huang2026unrio} & 4D spectrum & learned + WLS & learned & yes & single-chip\\
    SDDiff~\cite{wang2025sddiff} & 4D spectrum & learned & no & no & single-chip\\
    RFWalk~\cite{song2026rfwalk} & R-A spectrum & learned & no & no & single-chip\\
    4DEgo~\cite{rai2023fourdego} & R-A-E spectrum & learned & no & no & cascade\\
    \midrule
    \sys & D-A spectrum & fixed & yes & no & single-chip\\
    \bottomrule
  \end{tabular}
\end{table*}

\end{document}